\documentclass[10pt,twocolumn,letterpaper]{article}

\usepackage[pagenumbers]{cvpr} 

\definecolor{cvprblue}{rgb}{0.21,0.49,0.74}
\definecolor{myblue}{HTML}{dbe4ff}
\usepackage[pagebackref,breaklinks,colorlinks,allcolors=cvprblue]{hyperref}
\usepackage{amsmath,booktabs,longtable,pdflscape,multicol,multirow}
\usepackage[table]{xcolor}   
\usepackage{bm}

\usepackage{graphicx}
\usepackage{arydshln} 
\usepackage{cuted}
\usepackage{caption}
\usepackage{xcolor}
\newcommand{\myparagraph}[1]{\vspace{1mm}\noindent{\bf #1}}

\usepackage{bbm}

\newcommand{\Lbranch}{\rule[0.1ex]{0.5pt}{1.2ex}\rule[0.1ex]{0.7em}{0.5pt}\,}

\usepackage{tikz,xcolor}
\usetikzlibrary{arrows.meta}
\definecolor{arrowpurple}{HTML}{B45BE2}
\definecolor{arrowblue}{HTML}{45B3C8}

\newcommand{\solidarrow}[1]{%
  \mathrel{\tikz[scale=0.4, baseline=-0.08cm]{%
    \fill[#1]
      (0,-0.09) --
      (0.96,-0.09) --
      (0.96,-0.17) --
      (1.33,0) --
      (0.96,0.17) --
      (0.96,0.09) --
      (0,0.09) -- cycle;
  }}%
}
\def\confName{CVPR} 
\def\confYear{2027}

\title{Pace Motion Your Way: Decoupling Content and Timing in Motion Tokenization}

\author{Yoonhyeok Choi\thanks{Equal contribution}
\quad
Youngmin Kim${}^{*}$
\quad
Donghyun Kim
\quad
Junhyeok Kim
\quad
Seong Jae Hwang\thanks{Corresponding Author} \\
Yonsei University \\
{\tt\small \{choiyh592, winston1214, danny0103, timespt, seongjae\}@yonsei.ac.kr} 
}

\begin{document}
\maketitle
\begingroup
\renewcommand{\thefootnote}{}
\footnotetext{Project page: \url{https://choiyh592.github.io/KATok}}
\endgroup
\begin{strip}
    \vspace{-50pt}
    \centering
    \includegraphics[width=\textwidth]{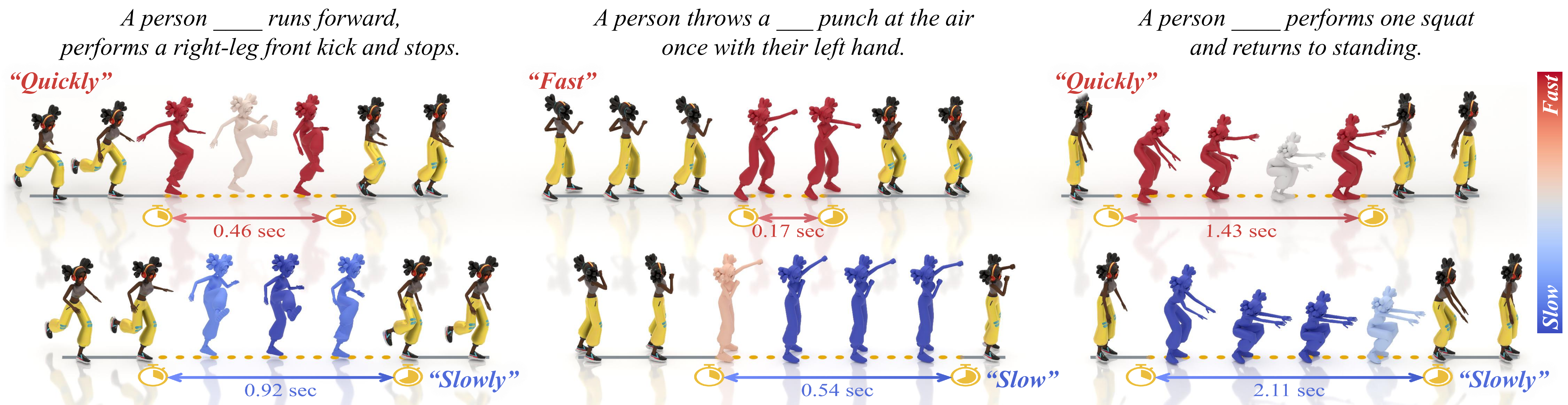}
    \captionsetup{hypcap=false}
    \captionof{figure}{Controllable motion generation with KATok. By decoupling motion content from temporal pacing, KATok enables flexible speed control through pacing tokens. As illustrated, our model generates motion at different execution speeds while preserving text semantics.}
    \captionsetup{hypcap=true}
    \label{fig:teaser}
\end{strip}

\begin{abstract}
Discrete motion tokenization has been widely adopted for text-to-motion generation, enabling compact representations for generative modeling. 
However, existing tokenization typically encodes motion at fixed temporal intervals, coupling motion content with execution speed. This leads to inconsistent token representations of the same movement across different execution speeds.
To address this limitation, we propose the Kinematic Arc-Length Tokenizer (\textbf{KATok}), which decouples motion content and temporal pacing by arc-length reparametrization and encodes them into complementary token streams. 
Content tokens represent what movement is performed, while pacing tokens encode when each part occurs. 
This decomposition enables consistent content representations while making temporal pacing an explicit target for generation.
We leverage this structure in a text-conditioned generator that first predicts content tokens, followed by pacing tokens conditioned on the generated content and text.
By reconstructing motion from both streams, KATok enables flexible pacing control while preserving the underlying movement. On HumanML3D and Motion-X, our method achieves high-quality motion reconstruction and text-to-motion generation. Further analyses confirm the stability of content representations across different execution speeds, demonstrating the effectiveness of decoupling motion content from temporal pacing.
\end{abstract}    
\section{Introduction}
Human motion generation has attracted increasing research interest due to its broad applications in character animation for games~\cite{dartcontrol,closed}, films~\cite{GeneratingAF,WriteAnAnimationHT}, and virtual environments~\cite{humanise,lingo,humanml3d}. 
To enable intuitive specification of desired motions through natural language, extensive research has explored text-conditioned motion generation~\cite{temos,mdm,motiondiffuse,mld,remodiffuse}.
Among these approaches, discrete motion tokenization has emerged as a prominent paradigm by converting continuous motions into compact discrete sequences for effective generative modeling~\cite{tm2t,motiongpt,mmm,momask,bamm}.

Despite these advances, representing motion consistently across temporal variations remains challenging, as the same movement can be performed at different speeds while following similar trajectories~\cite{raket2016timing,anirudh2017elastic}.
Existing motion tokenization methods typically encode motion sequences sampled at fixed temporal intervals~\cite{t2mgpt,momask,lgtok}, implicitly coupling motion content with its temporal execution. 
Consequently, variations in execution speed can produce different token representations even when the underlying motion path remains similar, making it difficult to preserve consistent motion content representations across different speeds.

This motivates a representation that explicitly separates \emph{what movement is performed} from \emph{when each part of the movement occurs}. From a kinematic perspective, motion can be viewed as a path through pose space, with its temporal parameterization determining how the path is traversed. Prior studies have explored rate-invariant representations~\cite{anirudh2017elastic,gam} and motion retiming techniques~\cite{witkin1995motion,DeepMW,kovar2003registration,hsu2005style,bienvenuretiming}, respectively emphasizing the preservation of motion content and the modification of temporal progression. 
However, jointly representing motion content and temporal pacing while preserving their independence remains challenging in discrete motion tokenization.
These considerations lead us to ask \emph{``How can we preserve motion content across different execution speeds while explicitly modeling temporal pacing?''}

To address this question, we introduce the \textbf{K}inematic \textbf{A}rc-Length \textbf{Tok}enizer (\textbf{KATok}), a motion tokenization framework that represents motion content and temporal pacing through two complementary discrete streams. \textbf{(i)} Content tokens (\emph{What}) encode the arc-length-parameterized pose path into a fixed number of discrete slots, reducing sensitivity to motion speed. \textbf{(ii)} Pacing tokens (\emph{When}) capture how time is allocated along the path, including within-action pacing variations. Building on this representation, we build a text-conditioned generator that predicts content tokens first, followed by pacing tokens conditioned on the generated content and text description. By decoding motion from both streams, KATok enables flexible pacing control while preserving the underlying motion content (Figure~\ref{fig:teaser}). 

We demonstrate the effectiveness of KATok on HumanML3D~\cite{humanml3d} and Motion-X~\cite{motionx}. KATok achieves state-of-the-art reconstruction and generation performance while maintaining strong text-motion alignment. Furthermore, token-swapping and re-timing experiments demonstrate the stability of content representations across different execution speeds, while qualitative results illustrate flexible pacing control over the same underlying motion semantics.

Our contributions are summarized as follows:
\begin{itemize}
    \item We propose KATok, an arc-length-based motion tokenizer  decoupling motion content and temporal pacing into separate streams, enabling re-timing-robust representations.
    \item We develop a text-conditioned generation framework that predicts content tokens followed by conditional pacing tokens, enabling flexible control over temporal execution.
    \item We demonstrate state-of-the-art motion fidelity on HumanML3D and Motion-X, and validate content preservation and re-timing robustness.
\end{itemize}
\section{Related Work}

\myparagraph{Text-driven Human Motion Generation.}
Early text-to-motion methods learn cross-modal mappings through sequence encoders and aligned embeddings~\cite{language2pose,ghosh2021synthesis,motionclip}, while adversarial and variational learning captures motion diversity~\cite{text2action,humanml3d}.
Diffusion models frame synthesis as text-conditioned denoising~\cite{mdm,motiondiffuse,stablemofusion}, with retrieved examples or physical priors providing additional guidance~\cite{remodiffuse,physdiff}.
Discrete approaches instead model motion as token sequences~\cite{attt2m,scamo,momask,dimo}, with bidirectional and hierarchical prediction incorporating broader motion context into generation~\cite{zheng2026next,scalemogen}.
Hybrid models couple discrete token generation with continuous synthesis to recover fine-grained motion dynamics~\cite{discord}.
In these frameworks, the sequence length is either provided as input, predicted from text by a separate length estimator~\cite{humanml3d}, or determined implicitly by an end token during autoregressive decoding~\cite{t2mgpt}, while the temporal progression within that length is produced jointly with the motion content.

\myparagraph{Motion Tokenization.}
Motion tokenization compresses motion sequences into compact representations for generative modeling.
Continuous methods learn latent representations through autoencoders~\cite{temos,mld,mardm}, while discrete methods employ vector or scalar quantization~\cite{vqvae,vqvae2,fsq} for autoregressive or masked generation~\cite{tm2t,t2mgpt,mmm}.
Most discrete tokenizers use fixed temporal downsampling, producing token sequences whose lengths scale with motion duration.
Recent approaches improve representation capacity through residual or multi-scale quantization~\cite{momask,mosa}, causal tokenization~\cite{motiga}, or language-guided tokenization~\cite{lgtok}.

\myparagraph{Motion Content and Timing.}
Separating motion content from timing has been widely studied.
Prior works achieve rate invariance through temporal alignment~\cite{dtw,deepctw,vemulapalli2014lie} or elastic representations~\cite{srvf,su2014rate,tsrvf,benamor2016action,anirudh2017elastic}.
GAM~\cite{gam} similarly parameterizes robot actions by arc-length, retaining timing as a scalar speed factor per action chunk.
For motion synthesis, existing methods control timing through temporal warping~\cite{witkin1995motion,DeepMW,kovar2003registration,hsu2005style} or learned phase variables~\cite{deepphase}.
\newcommand{\R}{\mathbb{R}}
\newcommand{\x}{\mathbf{x}}
\newcommand{\p}{\mathbf{p}}
\newcommand{\y}{\mathbf{y}}
\newcommand{\z}{\mathbf{z}}
\newcommand{\cc}{\mathbf{c}}
\newcommand{\bb}{\mathbf{b}}
\newcommand{\dd}{\mathbf{d}}
\newcommand{\bA}{\mathbf{a}}
\newcommand{\Enc}{\mathcal{E}}
\newcommand{\Dec}{\mathcal{D}}
\newcommand{\PE}{\phi}
\newcommand{\LN}{\operatorname{LN}}
\newcommand{\onehot}{\operatorname{onehot}}
\newcommand{\CE}{\operatorname{CE}}
\newcommand{\nK}{K}            
\newcommand{\nQ}{Q}            
\newcommand{\nL}{L}            

\begin{figure*}
    \centering
    \includegraphics[width=\linewidth]{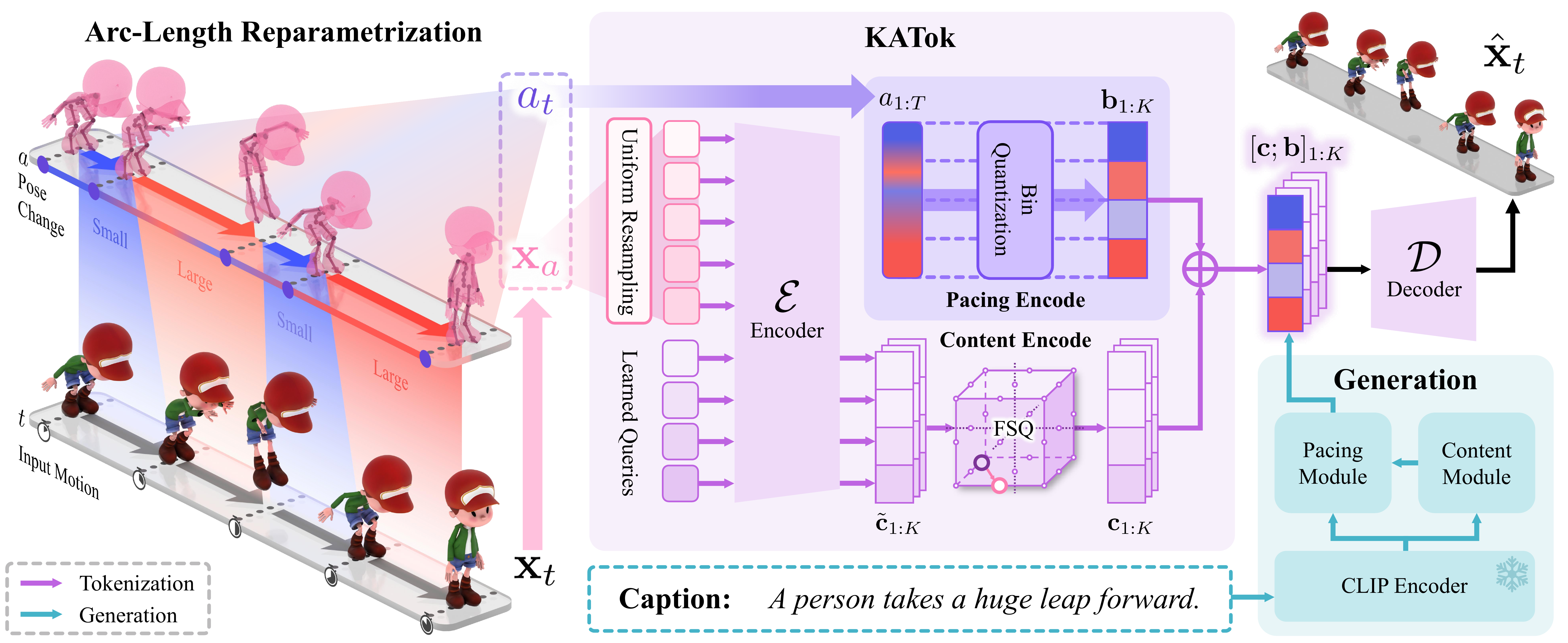}
    \caption{Overview of our pipeline. Given a motion $\small\mathbf{x}_t$,
            arc-length reparametrization separates the pose and root path $\small\mathbf{x}_a$
            (\emph{what}) from its pacing $a_t$ (\emph{when}). The path is encoded into $\small\tilde{\mathbf{c}}_{1:K}$ and quantized into content tokens $\small\mathbf{c}_{1:K}$, and the pacing is quantized into pacing tokens
            $\small\mathbf{b}_{1:K}$. Together, they jointly reconstruct $\small\hat{\mathbf{x}}_t$.
            For generation, $\small [\mathbf{c}; \mathbf{b}]_{1:K}$ is generated sequentially from text.}
    \label{fig:katok_overview}
\end{figure*}

\section{Method}
In this section, we describe \textbf{(i)} kinematic arc-length tokenization that decouples motion content from temporal pacing into separate token streams (Sec.~\ref{sec:arc-length}), and \textbf{(ii)} text-conditioned motion generation that predicts content tokens followed by pacing tokens conditioned on the generated content (Sec.~\ref{sec:t2m-gen}).
An overview of our framework is illustrated in Figure~\ref{fig:katok_overview}.


\subsection{Kinematic Arc-Length Tokenization}
Directly tokenizing frame-indexed motion entangles the motion trajectory with its execution timing.
To address this, we introduce KATok, which separates the underlying pose path from its temporal progression.
The tokenization pipeline is shown in the purple arrow $\solidarrow{arrowpurple}$ of~\Cref{fig:katok_overview}.

\myparagraph{Arc-Length Reparameterization.}
\label{sec:arc-length}
We adopt a compact motion representation $\mathbf{x}_t = [\mathbf{v}_t; \mathbf{p}_t]$, consisting of velocity and pose components and indexed in time $t\in \{1,\dots,T\}$ following prior work~\cite{mardm, lgtok}.
The velocity $\mathbf{v}_t$ captures how fast the body turns and moves via the angular and planar root velocities, while the pose $\p_t$ captures the root height and root-relative joint positions.
To get a timing-independent indicator of kinematic progress, we compute the cumulative distance $s_t$ along the pose trajectory and normalize it to $[0,1]$, yielding the \emph{normalized arc-length} $a_t$:
\begin{equation}
\small
  s_t = \sum_{\tau=2}^{t}
  \big\lVert \p_\tau-\p_{\tau-1}\big\rVert_2,
  \quad
  a_t=\frac{s_t}{s_T}.
  \label{eq:arclength}
\end{equation}
This indicator $a_t$ allows us to decompose the pose trajectory into the path map $\bm{\pi}: a \mapsto \mathbf{p}$ and the pacing map $\gamma: t \mapsto u$, so that $\p_t = \bm{\pi}(a_t)=\bm{\pi}\big(\gamma(t)\big)$. The path map captures \emph{what} movement is performed independently of time, while the pacing map enables recovery of \emph{when} it is performed. 

\myparagraph{Content Tokens.} 
To encode the time-independent path into discrete tokens, we uniformly sample 64 points in $[0,1]$ as

$$
\alpha^{(i)} = \frac{i-1}{63}, \quad i\in\{1,\ldots,64\}.
$$

At each point $\alpha^{(i)}$, we obtain the corresponding pose $\bm{\pi}(\alpha^{(i)})$ and absolute root coordinates $\bm{\rho}(\alpha^{(i)})$, forming a motion sample $\mathbf{x}^{(i)}=[\bm{\pi}(\alpha^{(i)});\bm{\rho}(\alpha^{(i)})]$.
We use a transformer encoder $\mathcal{E}$ with $K=48$ learnable queries to encode the 64 motion samples $\{\mathbf{x}^{(i)}\}_{i=1}^{64}$ into $K$ latent vectors $\tilde{\mathbf{c}}_{1:K}$. Each query attends to all motion samples, while causal attention is applied among the queries, following \citet{eostok}. Finally, we discretize the latent vectors using FSQ~\cite{fsq}, yielding discrete \emph{content tokens} $\mathbf{c}_{1:K} \in \mathbb{R}^{K \times N}$.

\begin{figure}
    \centering
    \includegraphics[width=\linewidth]{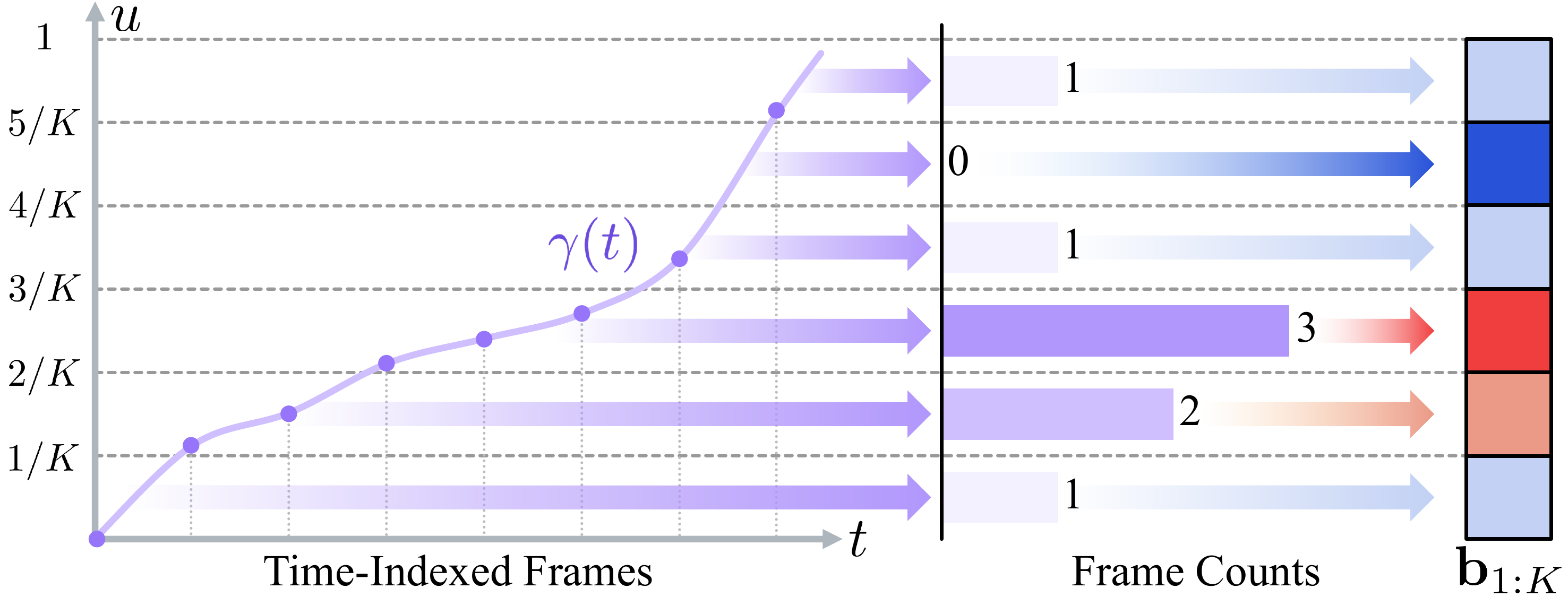}
    \caption{Pacing tokenization. The range $[0, 1]$ is divided into $K$ uniform intervals, and the frame counts in each interval are binned to obtain the pacing tokens $\mathbf{b}_{1:K}$. We use $K=6$ for visualization.}
    \label{fig:pacing}
\end{figure}

\myparagraph{Pacing Tokens.}
To encode the translation from temporal pacing to kinematic progress, we divide the range of normalized arc-length $[0,1]$ into $K$ equal intervals. As illustrated in \Cref{fig:pacing}, we count the number of frames in each interval, with the counts indicating how much time is spent in each interval. Each frame count is assigned to a predefined bin, and the corresponding bin indices form the \emph{pacing tokens} $\mathbf{b}_{1:K}$. We refer to this process of separating motion into content and pacing tokens as Kinematic Arc-Length Tokenization (KATok), which enables control over temporal pacing while preserving the underlying motion content.

\myparagraph{Motion Decoding.}
The decoder $\mathcal D$ reconstructs the motion $\hat{\mathbf x}_{1:T}$ from the two token streams $[\mathbf{c}; \mathbf{b}]_{1:K}$ by sequentially applying a pacing recovery module and a reconstruction module.
A parameter-free \emph{pacing recovery module} converts each pacing token into the mean frame count of its corresponding bin. These frame counts are used to construct the pacing map $\hat\gamma:t\mapsto a$.
From the recovered pacing map, we compute the arc-length coordinates $\hat a_t=\hat\gamma(t)$, local rates $\hat r_t=\hat a_{t+1}-\hat a_t$, and mean rate $\bar r$. Second, a transformer \emph{reconstruction module} $\mathcal{D}_{\mathrm{recon}}$ combines the content tokens with these features to reconstruct the motion:
\begin{equation}
\small
\hat{\mathbf{x}}_t =
\mathcal{D}_{\mathrm{recon}}\big(\mathbf{c}_{1:K},\{\hat{a}_t\}_{t=1}^T,\{\hat{r}_t\}_{t=1}^T,\bar{r}\big).
\end{equation}
We jointly train the tokenizer and decoder using weighted mean-squared error (MSE) on motion features and mean per-joint position error (MPJPE) on root-relative joint positions. After training, we freeze the tokenizer and decoder for downstream generation (Sec.~\ref{sec:t2m-gen}). Additional training details are provided in Supp.~B.4.

\begin{table*}[t]
\centering
\caption{Comparison with state-of-the-art text-to-motion generation methods. \#Tokens reports the number of discrete token positions, with KATok using 48 slots, each containing 20 four-level code digits (\emph{content}) and a 20-level scalar (\emph{pacing}). \textbf{Bold} and \underline{underlined} indicate the best and second-best results, respectively, excluding real motions. $\dagger$ indicates our reimplementation results for our motion representation.}

\label{tab:katok-generation}
\resizebox{\textwidth}{!}{%
\begin{tabular}{l c ccc c c c c}
\toprule
\multirow{2}{*}{Method} & \multirow{2}{*}{\#Tokens} & \multicolumn{3}{c}{R-Precision $\uparrow$} & \multirow{2}{*}{gFID $\downarrow$} & \multirow{2}{*}{MM-Dist $\downarrow$} & \multirow{2}{*}{MModality $\uparrow$} & \multirow{2}{*}{CLIP-Score $\uparrow$} \\
\cmidrule(lr){3-5}
 & & Top-1 & Top-2 & Top-3 & & & & \\
\specialrule{\lightrulewidth}{0pt}{0pt}
\rowcolor{gray!20}
\multicolumn{9}{l}{\textbf{\textit{HumanML3D}}} \\
\rowcolor{white}
Real motions & -- & $0.501^{\pm.002}$ & $0.696^{\pm.003}$ & $0.792^{\pm.002}$ & $0.000^{\pm.000}$ & $3.251^{\pm.010}$ & -- & $0.639^{\pm.001}$ \\ \hdashline
MotionDiffuse~\cite{motiondiffuse} & -- & $0.450^{\pm.006}$ & $0.641^{\pm.005}$ & $0.753^{\pm.005}$ & $0.778^{\pm.005}$ & $3.490^{\pm.023}$ & $\mathbf{3.179}^{\pm.046}$ & $0.606^{\pm.004}$ \\
T2M-GPT~\cite{t2mgpt} & 49 & $0.470^{\pm.003}$ & $0.659^{\pm.002}$ & $0.758^{\pm.002}$ & $0.335^{\pm.003}$ & $3.505^{\pm.017}$ & $2.018^{\pm.053}$ & $0.607^{\pm.005}$ \\
MMM~\cite{mmm} & 49 & $0.487^{\pm.003}$ & $0.683^{\pm.003}$ & $0.782^{\pm.001}$ & $0.132^{\pm.004}$ & $3.359^{\pm.009}$ & $1.241^{\pm.073}$ & $0.635^{\pm.003}$ \\
MoMask~\cite{momask} & 294 & $0.490^{\pm.004}$ & $0.687^{\pm.003}$ & $0.786^{\pm.003}$ & $0.116^{\pm.006}$ & $3.353^{\pm.010}$ & $1.263^{\pm.079}$ & $0.637^{\pm.003}$ \\
StableMoFusion~\cite{stablemofusion} & -- & $0.510^{\pm.002}$ & $0.710^{\pm.003}$ & $0.810^{\pm.003}$ & $0.177^{\pm.006}$ & $3.182^{\pm.009}$ & $1.969^{\pm.053}$ & $0.654^{\pm.001}$ \\
DisCoRD~\cite{discord} & -- & $0.492^{\pm.003}$ & $0.690^{\pm.003}$ & $0.790^{\pm.003}$ & $0.117^{\pm.004}$ & $3.306^{\pm.008}$ & $1.369^{\pm.061}$ & $0.640^{\pm.001}$ \\
MARDM~\cite{mardm} & -- & $0.500^{\pm.004}$ & $0.695^{\pm.003}$ & $0.795^{\pm.003}$ & $0.114^{\pm.007}$ & $3.270^{\pm.009}$ & $\underline{2.231}^{\pm.071}$ & $0.642^{\pm.002}$ \\
MoSa~\cite{mosa} & 236 & $0.518^{\pm.002}$ & $0.712^{\pm.002}$ & $0.809^{\pm.002}$ & $0.064^{\pm.004}$ & $3.150^{\pm.008}$ & $1.789^{\pm.056}$ & $0.657^{\pm.001}$ \\
ScaleMoGen$^{\dagger}$~\cite{scalemogen}& 864 & $\underline{0.546}^{\pm.007}$ & $\mathbf{0.746}^{\pm.005}$ & $\mathbf{0.838}^{\pm.005}$ & ${0.647}^{\pm.035}$ & ${\underline{2.989}}^{\pm.018}$ & $1.564^{\pm.155}$ & ${0.650}^{\pm.002}$ \\
LG-Tok~\cite{lgtok} & 236 & ${0.542}^{\pm.003}$ & ${0.736}^{\pm.002}$ & ${0.830}^{\pm.002}$ & $\underline{0.057}^{\pm.003}$ & $2.997^{\pm.010}$ & $1.540^{\pm.059}$ & $\underline{0.669}^{\pm.001}$ \\
\rowcolor{myblue}
KATok (Ours) & 48 & $\mathbf{0.552}^{\pm.003}$ & $\underline{0.745}^{\pm.003}$ & $\underline{0.836}^{\pm.003}$ & $\mathbf{0.033}^{\pm.002}$ & $\mathbf{2.935}^{\pm.007}$ & $1.417^{\pm.037}$ & $\mathbf{0.673}^{\pm.001}$ \\
\specialrule{\lightrulewidth}{0pt}{0pt}
\rowcolor{gray!20}
\multicolumn{9}{l}{\textbf{\textit{Motion-X}}} \\
\rowcolor{white}
Real motions & -- & $0.595^{\pm.002}$ & $0.787^{\pm.001}$ & $0.868^{\pm.001}$ & $0.000^{\pm.000}$ & $3.717^{\pm.007}$ & -- & $0.672^{\pm.000}$ \\ \hdashline
MotionDiffuse~\cite{motiondiffuse} & -- & $0.559^{\pm.003}$ & $0.752^{\pm.002}$ & $0.839^{\pm.001}$ & $0.954^{\pm.014}$ & $4.167^{\pm.023}$ & $2.476^{\pm.098}$ & $0.660^{\pm.001}$ \\
T2M-GPT~\cite{t2mgpt} & 49 & $0.470^{\pm.003}$ & $0.644^{\pm.002}$ & $0.735^{\pm.003}$ & $1.085^{\pm.032}$ & $5.488^{\pm.023}$ & $\mathbf{12.807}^{\pm.405}$ & $0.622^{\pm.001}$ \\
MMM~\cite{mmm} & 49 & $0.424^{\pm.002}$ & $0.600^{\pm.002}$ & $0.695^{\pm.002}$ & $2.918^{\pm.036}$ & $6.098^{\pm.019}$ & $2.342^{\pm.193}$ & $0.607^{\pm.001}$ \\
MoMask~\cite{momask} & 294 & $0.502^{\pm.003}$ & $0.694^{\pm.002}$ & $0.790^{\pm.002}$ & $0.247^{\pm.008}$ & $4.832^{\pm.009}$ & $2.715^{\pm.091}$ & $0.644^{\pm.001}$ \\
StableMoFusion~\cite{stablemofusion} & -- & $0.474^{\pm.003}$ & $0.682^{\pm.002}$ & $0.787^{\pm.002}$ & $0.213^{\pm.008}$ & $4.888^{\pm.014}$ & $2.985^{\pm.111}$ & $0.607^{\pm.001}$ \\
DisCoRD~\cite{discord} & -- & $0.518^{\pm.002}$ & $0.714^{\pm.002}$ & $0.808^{\pm.002}$ & $0.164^{\pm.008}$ & $4.614^{\pm.014}$ & $2.417^{\pm.112}$ & $0.649^{\pm.000}$ \\
MARDM~\cite{mardm} & -- & $0.528^{\pm.003}$ & $0.727^{\pm.001}$ & $0.820^{\pm.002}$ & $0.147^{\pm.009}$ & $4.433^{\pm.018}$ & $3.077^{\pm.066}$ & $0.643^{\pm.001}$ \\
MoSa~\cite{mosa} & 236 & $0.513^{\pm.002}$ & $0.703^{\pm.002}$ & $0.796^{\pm.002}$ & $0.210^{\pm.009}$ & $4.783^{\pm.013}$ & $\underline{3.167}^{\pm.122}$ & $0.654^{\pm.001}$ \\
ScaleMoGen$^{\dagger}$~\cite{scalemogen} & 864 & $0.493^{\pm.006}$ & $0.696^{\pm.006}$ & $0.797^{\pm.005}$ & $1.072^{\pm.029}$ & $4.778^{\pm.028}$ & $3.025^{\pm.300}$ & $0.589^{\pm.001}$ \\
LG-Tok~\cite{lgtok} & 236
& $\underline{0.582}^{\pm.002}$
& $\underline{0.775}^{\pm.001}$
& $\underline{0.858}^{\pm.001}$
& $\underline{0.088}^{\pm.006}$
& $\underline{3.844}^{\pm.009}$
& $2.294^{\pm.088}$
& $\underline{0.682}^{\pm.000}$ \\
\rowcolor{myblue}
KATok (Ours) & 48 & $\mathbf{0.619}^{\pm.003}$ & $\mathbf{0.803}^{\pm.002}$ & $\mathbf{0.878}^{\pm.001}$ & $\mathbf{0.070}^{\pm.005}$ & $\mathbf{3.521}^{\pm.011}$ & $1.663^{\pm.089}$ & $\mathbf{0.706}^{\pm.000}$ \\
\specialrule{\heavyrulewidth}{0pt}{\belowrulesep}
\end{tabular}}
\end{table*}

\subsection{Text-Conditioned Motion Generation}
\label{sec:t2m-gen}
To generate motion from text, we leverage the distinct token streams for motion content and temporal pacing.
Since temporal pacing depends on the underlying motion content, we first predict content tokens from text, then generate pacing tokens conditioned on the predicted content.

\myparagraph{Content Module.}
The content module is a masked bidirectional Transformer that predicts content tokens conditioned on CLIP~\cite{clip} text features $\tau$ and target duration $T$~\cite{momask}.
To train the module, we obtain content tokens from the frozen tokenizer and randomly mask a subset of their elements using a binary retention mask $\mathcal{M}^{(i)}\!\in\!\{0,1\}^{K\times N}$.
Then, the module predicts each masked element conditioned on the unmasked elements.
We optimize the content module using the masked prediction loss:
\begin{equation}
\small
\mathcal{L}_{\mathrm{content}}
\!=\! -\frac{1}{m^{(i)}}
\sum_{k,n} (1\!-\!\mathcal{M}^{(i)}_{k,n})
\log p_{\theta}(\mathbf{c}^{(i)}_{k,n} \!\mid\!
\mathbf{c}^{(i)}\odot\mathcal{M}^{(i)},\tau,T),
\label{eq:lpath}
\end{equation}
where $m^{(i)}=\sum_{k,n}(1-\mathcal M^{(i)}_{k,n})$ is the number of masked elements and $\theta$ denotes the parameters of the content module.
We additionally apply text-condition dropout to enable classifier-free guidance~\cite{cfg}.

\begin{figure*}[t]
    \centering
    \includegraphics[width=\linewidth]{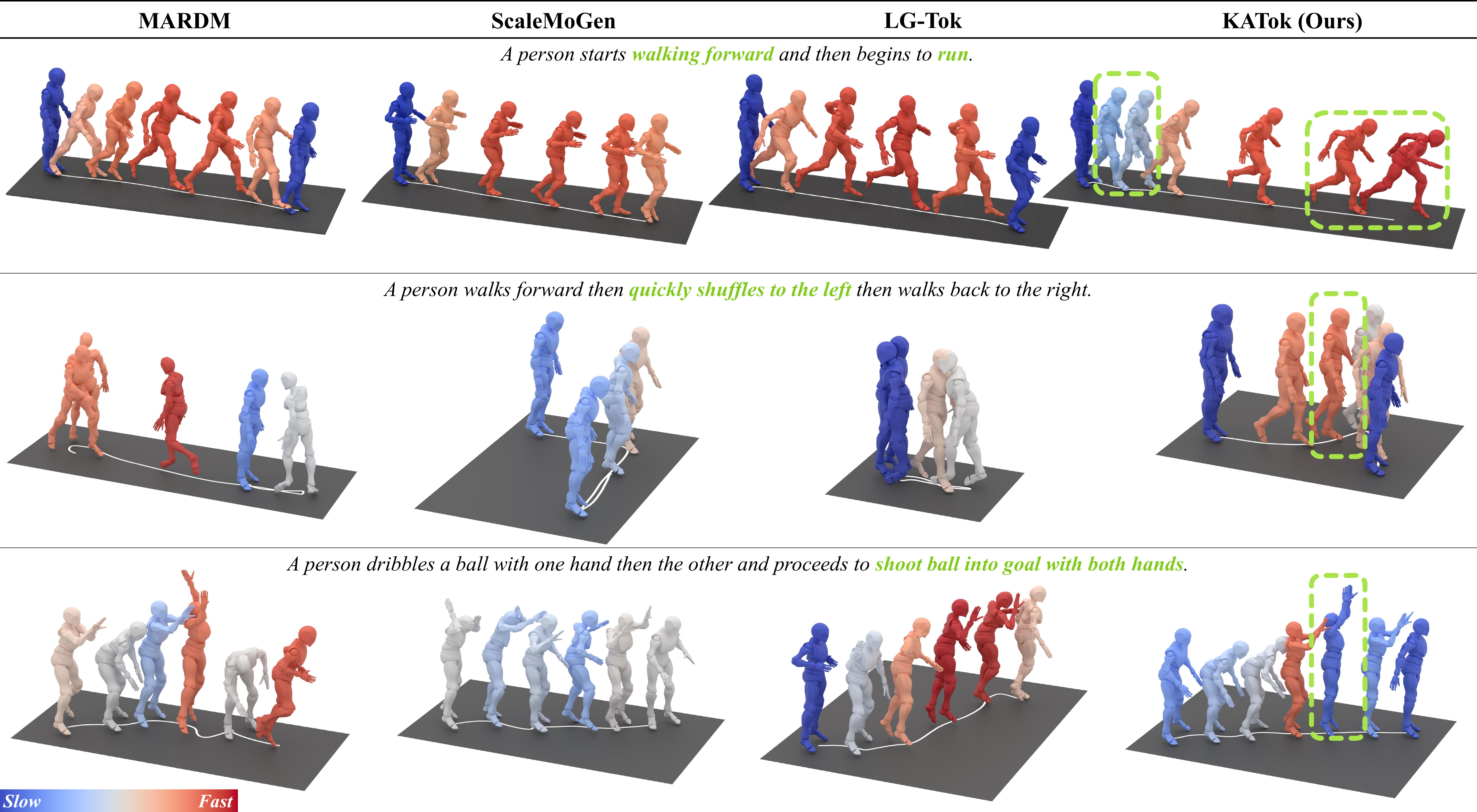}
    \caption{Qualitative comparisons of text-to-motion generation. Colors represent the mean joint speed, ranging from \textcolor{blue}{blue} (slow) to \textcolor{red}{red} (fast). White lines on the ground indicate the motion trajectories. \textcolor[HTML]{82C91E}{Green boxes} mark the key action phases generated by KATok, corresponding to the \textcolor[HTML]{82C91E}{highlighted phrases} in the text prompts.}
    \label{fig:qualitative_results}
\end{figure*}

\myparagraph{Pacing Module.}
The pacing module takes the content tokens generated by the content module and predicts pacing tokens that indicate how time is allocated along the motion path. Specifically, an autoregressive Transformer predicts a pacing token $\mathbf{b}_k$ for each of the $K$ path intervals, conditioned on the complete content token sequence $\mathbf{c}$, text features $\tau$, target duration $T$, and previously generated pacing tokens $\mathbf{b}_{<k}$. To guide the allocation of the remaining frames, the module additionally takes the cumulative number of frames allocated to preceding intervals as input. We train the pacing module using the autoregressive cross-entropy loss:
\begin{equation}
\small
\mathcal{L}_{\mathrm{pace}}
= -\frac{1}{K}\sum_{k=1}^{K}
\log p_{\phi}(\mathbf{b}_k\mid
\mathbf{b}_{<k},\mathbf{c},\tau,T),
\end{equation}
where $\phi$ denotes the parameters of the pacing module.

\myparagraph{Training and Inference.}
We first train the content module with $\mathcal{L}_{\mathrm{path}}$, then jointly optimize both modules with
\begin{equation}
\small
\mathcal{L}_{\mathrm{gen}}
= \mathcal{L}_{\mathrm{content}}
+ \lambda_{d} \mathcal{L}_{\mathrm{pace}},
\label{eq:lgen}
\end{equation}
where $\lambda_{d}$ is the weighting coefficient for the pacing loss.
Since the reconstruction module $\mathcal{D}_{\mathrm{recon}}$ is trained without text conditioning, we introduce a lightweight adapter that uses final module hidden states and text features to refine the reconstructed motion.
At inference, the content module generates content tokens through confidence-based iterative unmasking~\cite{maskgit} with classifier-free guidance.
The pacing module then autoregressively generates pacing tokens conditioned on the predicted content tokens.
Finally, the generated tokens are decoded into continuous motion using the frozen decoder and the text-conditioned adapter.
Additional implementation details are provided in Supp.~C.
\section{Experiments}
\noindent \textbf{Datasets.}
We evaluate KATok on HumanML3D~\cite{humanml3d} and Motion-X~\cite{motionx}, with KIT-ML~\cite{kitml} additionally reported in the Supp.~E.1.
HumanML3D contains 14,616 motions and 44,970 text descriptions.
For Motion-X, we follow the HumanML3D protocol and exclude sequences longer than 200 frames, yielding 37,751 motions and 61,637 descriptions.
We adopt an 80/5/15 train/validation/test split and use the 67-dimensional motion representation from~\cite{mardm,lgtok} across HumanML3D and Motion-X.

\myparagraph{Evaluation Metrics.}
Following prior works~\cite{mdm,lgtok,discord}, we evaluate text-to-motion using generation FID (gFID) for motion fidelity, R-Precision (Top-1/2/3), MM-Dist, and CLIP-score for text-motion alignment, and Multimodality for diversity.
For motion reconstruction, we report FID (rFID) and MPJPE to assess distributional fidelity and joint-level accuracy.
To assess content and pacing disentanglement, we evaluate token swapping using DTW-MPJPE and R-Precision (Top-1).
We further assess retiming robustness using Symbol Retention Rate (SRR) for discrete code agreement and Centered Cosine Similarity (CCS) for latent consistency after subtracting a fixed model-specific mean.

\myparagraph{Setup.}
All experiments are conducted on four NVIDIA RTX A6000 GPUs.
We report results averaged over 20 evaluation runs, with 95\% confidence intervals.

\begin{table}[t]
\centering
\caption{Motion reconstruction results on HumanML3D and Motion-X.
KATok evaluates its frozen tokenizer with quantized pacing.
\textbf{Bold} and \underline{underlined} indicate the best and second-best results, respectively.}
\label{tab:katok-reconstruction}
\small
\setlength{\tabcolsep}{6pt}
\begin{tabular}{c l ccc}
\toprule
& Method & rFID $\downarrow$ & Top-1 $\uparrow$ & MPJPE $\downarrow$ \\
\specialrule{\lightrulewidth}{0pt}{0pt}

\multirow{7}{*}{\rotatebox[origin=c]{90}{HumanML3D}}
& Real motions & $0.000^{\pm.000}$ & $0.501^{\pm.002}$ & $0.00$ \\
\cdashline{2-5}
& T2M-GPT & $0.081^{\pm.001}$ & $0.483^{\pm.003}$ & $72.6$ \\
& MoMask & $0.029^{\pm.001}$ & $0.497^{\pm.002}$ & $31.5$ \\
& MoSa & $0.023^{\pm.000}$ & $0.496^{\pm.003}$ & $43.0$ \\
& ScaleMoGen$^{\dagger}$ & $\underline{0.018}^{\pm.000}$ & $\underline{0.500}^{\pm.007}$ & $\mathbf{18.4}$ \\
& LG-Tok & $0.022^{\pm.000}$ & $\mathbf{0.502}^{\pm.002}$ & $39.0$ \\
& \cellcolor{myblue}KATok (Ours)
& \cellcolor{myblue}$\mathbf{0.008}^{\pm.000}$
& \cellcolor{myblue}$0.497^{\pm.002}$
& \cellcolor{myblue}$\underline{28.1}$ \\

\specialrule{\lightrulewidth}{0pt}{0pt}

\multirow{7}{*}{\rotatebox[origin=c]{90}{Motion-X}}
& Real motions & $0.000^{\pm.000}$ & $0.595^{\pm.002}$ & $0.00$ \\
\cdashline{2-5}
& T2M-GPT & $0.826^{\pm.011}$ & $0.497^{\pm.002}$ & $59.6$ \\
& MoMask & $0.394^{\pm.005}$ & $0.554^{\pm.002}$ & $24.9$ \\
& MoSa & $0.072^{\pm.001}$ & $0.558^{\pm.002}$ & $39.0$ \\
& ScaleMoGen$^{\dagger}$ & $0.171^{\pm.006}$ & $0.572^{\pm.006}$ & $\underline{20.7}$ \\
& LG-Tok & $\underline{0.041}^{\pm.001}$ & $\underline{0.577}^{\pm.002}$ & $31.0$ \\
& \cellcolor{myblue}KATok (Ours)
& \cellcolor{myblue}$\mathbf{0.027}^{\pm.001}$
& \cellcolor{myblue}$\mathbf{0.580}^{\pm.002}$
& \cellcolor{myblue}$\mathbf{18.7}$ \\

\specialrule{\heavyrulewidth}{0pt}{\belowrulesep}
\end{tabular}
\end{table}

\subsection{Comparison with State-of-the-Art Methods}
\label{sec:comparison_sota}
\myparagraph{Text-to-Motion Generation.}
For a consistent comparison, we report the baseline results from~\citet{lgtok},
which are obtained under the same motion representation~\cite{mardm} as ours.
As shown in Table~\ref{tab:katok-generation}, KATok achieves the best gFID, MM-Dist, and CLIP-Score across both datasets.
For R-Precision, KATok ranks first across all three levels on Motion-X, while achieving the best Top-1 and second-best Top-2 and Top-3 on HumanML3D.
These results demonstrate that KATok achieves both higher motion fidelity and stronger text-motion alignment, providing a compact yet expressive representation for text-conditioned motion generation.

\myparagraph{Qualitative Results.}
Figure~\ref{fig:qualitative_results} displays qualitative comparisons of our approach against previous studies~\cite{mardm, scalemogen,lgtok} on the HumanML3D test set. 
Our model generates more coherent motion sequences with distinct transitions in both action and execution speed. In particular, KATok captures the acceleration after being pushed and rapid lateral shuffling. In contrast, previous methods often exhibit less pronounced speed variations or incomplete action transitions. These results demonstrate that separating motion paths from pacing enables KATok to better capture both the intended actions and their temporal dynamics.

\begin{table*}[t]
\centering
\caption{Content-token stability under retiming on HumanML3D.
Linear warp factors indicate execution speed relative to the original motion, while sinusoidal warp amplitudes control the degree of nonlinear temporal distortion.
SRR measures discrete symbol retention (\%), and CCS measures pre-quantization latent similarity.
Higher values indicate greater stability.}
\label{tab:warp-probes}
\small
\setlength{\tabcolsep}{5.5pt}
\begin{tabular}{c l ccccc @{\hspace{8pt}} ccc}
\toprule
\multirow{2}{*}{}
& \multirow{2}{*}{Method}
& \multicolumn{5}{c}{Linear Warp (Speed Factor)}
& \multicolumn{3}{c}{Sinusoidal Warp (Amplitude)} \\
\cmidrule(lr){3-7} \cmidrule(l){8-10}
& & $0.5\times$ & $0.75\times$ & $1.25\times$
& $1.5\times$ & $2.0\times$
& $0.25$ & $0.50$ & $0.75$ \\
\midrule

\multirow{4}{*}{\rotatebox[origin=c]{90}{SRR (\%)}}
& MoMask
& $15.30^{\pm1.09}$ & $21.07^{\pm1.36}$ & $18.43^{\pm1.19}$
& $12.53^{\pm0.98}$ & $7.21^{\pm0.72}$
& $20.21^{\pm1.35}$ & $13.30^{\pm1.08}$ & $10.23^{\pm0.97}$ \\
& MoSA
& $15.62^{\pm1.08}$ & $22.62^{\pm1.25}$ & $21.48^{\pm1.13}$
& $14.94^{\pm0.89}$ & $8.83^{\pm0.63}$
& $23.31^{\pm1.09}$ & $14.92^{\pm0.86}$ & $10.94^{\pm0.75}$ \\
& LG-Tok
& $5.49^{\pm0.33}$ & $12.61^{\pm0.69}$ & $14.63^{\pm0.75}$
& $10.26^{\pm0.59}$ & $7.88^{\pm0.50}$
& $37.76^{\pm1.37}$ & $25.06^{\pm1.22}$ & $18.49^{\pm1.05}$ \\
& \cellcolor{myblue}KATok (Ours)
& \cellcolor{myblue}$\mathbf{74.72}^{\pm2.12}$
& \cellcolor{myblue}$\mathbf{73.48}^{\pm2.06}$
& \cellcolor{myblue}$\mathbf{69.09}^{\pm2.23}$
& \cellcolor{myblue}$\mathbf{63.00}^{\pm2.27}$
& \cellcolor{myblue}$\mathbf{48.94}^{\pm2.44}$
& \cellcolor{myblue}$\mathbf{71.46}^{\pm2.00}$
& \cellcolor{myblue}$\mathbf{67.04}^{\pm2.04}$
& \cellcolor{myblue}$\mathbf{61.11}^{\pm2.12}$ \\

\specialrule{\lightrulewidth}{0pt}{0pt}

\multirow{4}{*}{\rotatebox[origin=c]{90}{CCS}}
& MoMask
& $0.892^{\pm.009}$ & $0.945^{\pm.007}$ & $0.938^{\pm.009}$
& $0.901^{\pm.011}$ & $0.824^{\pm.015}$
& $0.825^{\pm.014}$ & $0.661^{\pm.022}$ & $0.552^{\pm.025}$ \\
& MoSA
& $0.738^{\pm.019}$ & $0.838^{\pm.014}$ & $0.826^{\pm.015}$
& $0.728^{\pm.019}$ & $0.570^{\pm.022}$
& $0.734^{\pm.020}$ & $0.577^{\pm.025}$ & $0.479^{\pm.026}$ \\
& LG-Tok
& $0.277^{\pm.023}$ & $0.411^{\pm.027}$ & $0.432^{\pm.028}$
& $0.334^{\pm.026}$ & $0.258^{\pm.023}$
& $0.800^{\pm.013}$ & $0.629^{\pm.020}$ & $0.524^{\pm.023}$ \\
& \cellcolor{myblue}KATok (Ours)
& \cellcolor{myblue}$\mathbf{0.998}^{\pm.001}$
& \cellcolor{myblue}$\mathbf{0.998}^{\pm.001}$
& \cellcolor{myblue}$\mathbf{0.998}^{\pm.001}$
& \cellcolor{myblue}$\mathbf{0.997}^{\pm.002}$
& \cellcolor{myblue}$\mathbf{0.993}^{\pm.002}$
& \cellcolor{myblue}$\mathbf{0.998}^{\pm.001}$
& \cellcolor{myblue}$\mathbf{0.997}^{\pm.002}$
& \cellcolor{myblue}$\mathbf{0.995}^{\pm.002}$ \\

\specialrule{\heavyrulewidth}{0pt}{\belowrulesep}
\end{tabular}
\end{table*}

\begin{figure*}
    \centering
    \includegraphics[width=\linewidth]{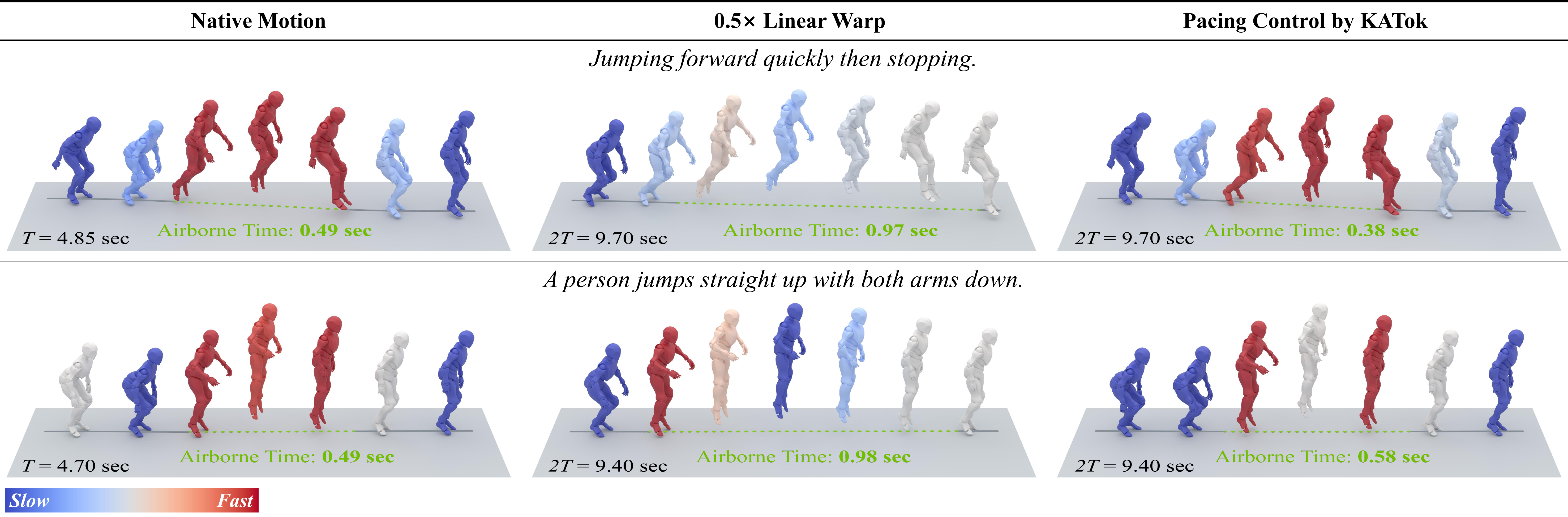}
    \caption{Results of pacing control. Linear warping prolongs airborne motion, while pacing control reallocates time to grounded phases.}
    \label{fig:swap}
\end{figure*}

\myparagraph{Motion Reconstruction.}
Table~\ref{tab:katok-reconstruction} compares the reconstruction performance of different motion tokenizers. KATok achieves the lowest rFID on both datasets, demonstrating its ability to preserve the overall motion distribution. Notably, while ScaleMoGen~\cite{scalemogen} employs 864 tokens, KATok uses only 48 path slots along with quantized pacing, achieving substantially lower rFID on both datasets. KATok also achieves the lowest MPJPE on Motion-X while maintaining competitive joint-level accuracy on HumanML3D. These results suggest that separating motion paths from their temporal executions enables compact representations while preserving high reconstruction fidelity.

\subsection{Separating Content from Pacing}
\label{sec:timing}

To demonstrate that our model successfully disentangles motion content from execution timing,
we show that changes in execution speed do not alter the underlying motion representation, 
while temporal pacing remains independently controllable.
We conduct three experiments addressing the following questions:
\textbf{(i)} whether content tokens remain stable under changes in execution speed,
\textbf{(ii)} whether the generated motion from the tokens also remains stable, and
\textbf{(iii)} whether this enables flexible pacing control with preserved natural motion dynamics.


\begin{table}[t]
\centering
\caption{Content preservation under token swapping on HumanML3D. \textcolor{blue}{Blue} markers indicate degradation relative to unmixed reconstruction, while \raisebox{0.5ex}{\textcolor{gray}{\rule{0.45em}{0.4ex}}} denotes negligible changes.}
\label{tab:pacing-mix}
\resizebox{\columnwidth}{!}{%
\begin{tabular}{clcc}
\toprule
Decoding Pacing & Content Tokens
& DTW-MPJPE $\downarrow$
& Top-1 $\uparrow$ \\
\midrule
\multirow{2}{*}{Slow$\rightarrow$Fast}
& Unmixed
& $14.76^{\pm0.98}\phantom{\textsubscript{\textcolor{blue}{$\blacktriangle$}.02}}$
& $0.505^{\pm0.044}$\phantom{\textsubscript{\textcolor{blue}{$\blacktriangledown$}.002}} \\
& \cellcolor{myblue}Mixed
& \cellcolor{myblue}$14.78^{\pm0.97}$\textsubscript{\textcolor{blue}{$\blacktriangle$}.02}
& \cellcolor{myblue}$0.503^{\pm0.043}$\textsubscript{\textcolor{blue}{$\blacktriangledown$}.002} \\
\specialrule{\lightrulewidth}{0pt}{0pt}
\multirow{2}{*}{Fast$\rightarrow$Slow}
&  Unmixed
& $15.88^{\pm1.13}$\phantom{\textsubscript{\textcolor{blue}{$\blacktriangle$}.02}}
& $0.498^{\pm0.044}$ \phantom{\textcolor{gray}{\rule{0.45em}{0.4ex}}} \\
& \cellcolor{myblue}Mixed
& \cellcolor{myblue}$15.90^{\pm1.13}$\textsubscript{\textcolor{blue}{$\blacktriangle$}.02}
& \cellcolor{myblue}$0.498^{\pm0.045}$~\textcolor{gray}{\rule{0.45em}{0.4ex}} \\
\specialrule{\heavyrulewidth}{0pt}{\belowrulesep}
\end{tabular}%
}
\end{table}

\begin{figure}[t]
    \centering
    \includegraphics[width=\linewidth]{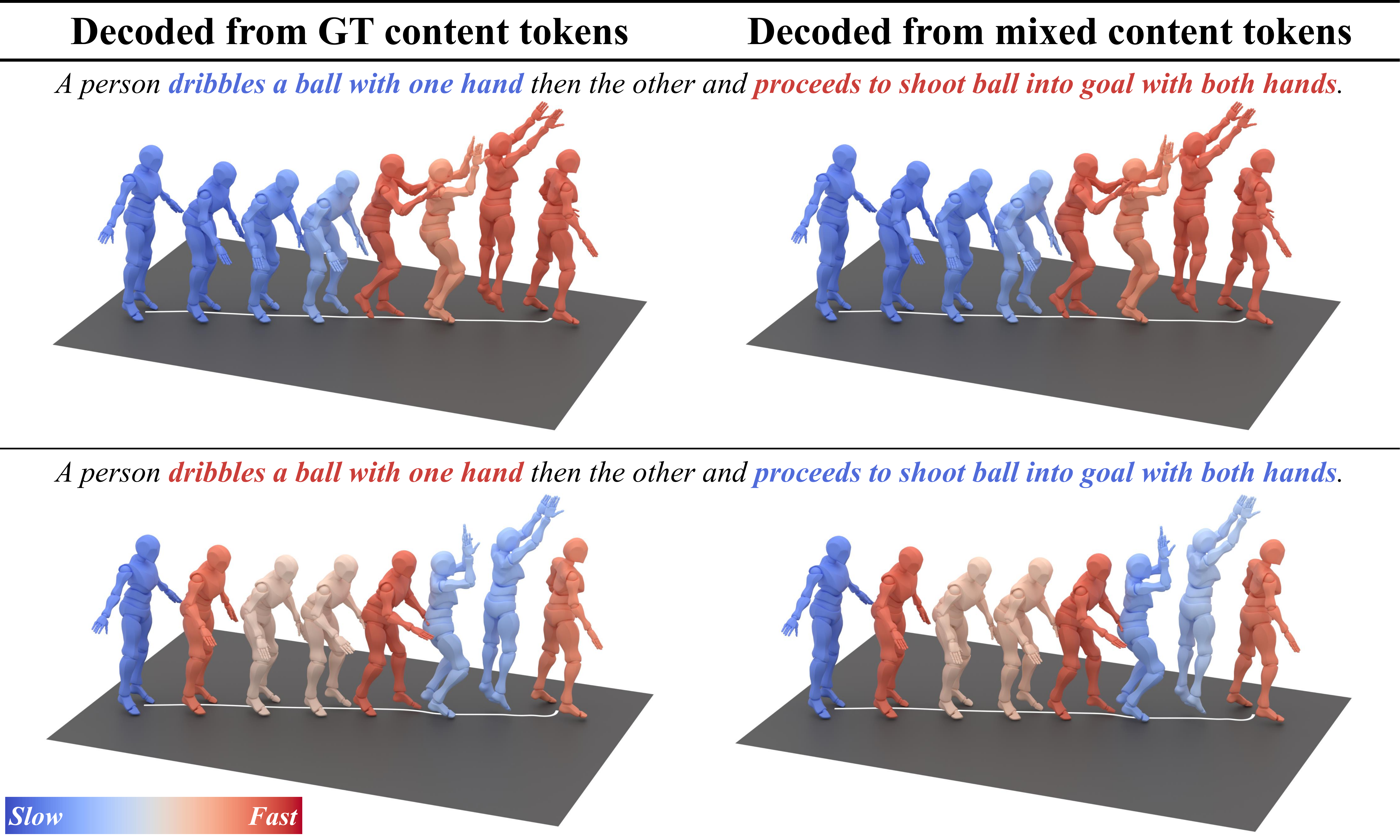}
    \caption{Qualitative results of content preservation under token swapping across different pacing conditions.}
    \label{fig:content_preservation}
\end{figure}

\myparagraph{Content-Token Stability.}
We examine whether content representations remain stable when the same motion is performed at different speeds.
To this end, we apply linear speed changes and nonlinear sinusoidal warps to the original motions, then independently tokenize the original and retimed sequences.
Stability is measured at both discrete and continuous levels using SRR and CCS of pre-quantization latents, respectively.
As shown in Table~\ref{tab:warp-probes}, KATok consistently outperforms existing tokenizers across all retiming conditions.
Although SRR decreases under stronger temporal distortions, it remains substantially higher than the baselines, while CCS stays above 0.99 across all conditions.
These results indicate that even when discrete symbols change, the underlying content representations remain highly consistent, demonstrating robustness to variations in execution timing.

\myparagraph{Content Preservation.}
We next investigate whether this token-level stability extends to decoded motions under different execution speeds.
To this end, we apply two temporal warps to each motion, producing slow-to-fast and fast-to-slow variants, which are independently encoded into content and pacing tokens.
We then compare reconstructions using each variant's own content and pacing tokens (Unmixed) against those using content tokens randomly selected from either variant at each position (Mixed), while keeping the pacing tokens unchanged.
As shown in Table~\ref{tab:pacing-mix}, mixing content tokens has negligible impact on reconstruction accuracy and text-motion alignment under either pacing condition.
Figure~\ref{fig:content_preservation} further shows that motions decoded from mixed content tokens closely resemble those decoded from the original content tokens under both pacing conditions.
Together, these results indicate that the stability observed at the token level is preserved in the output motion.


\begin{figure*}[t]
    \centering
    \includegraphics[width=\linewidth]{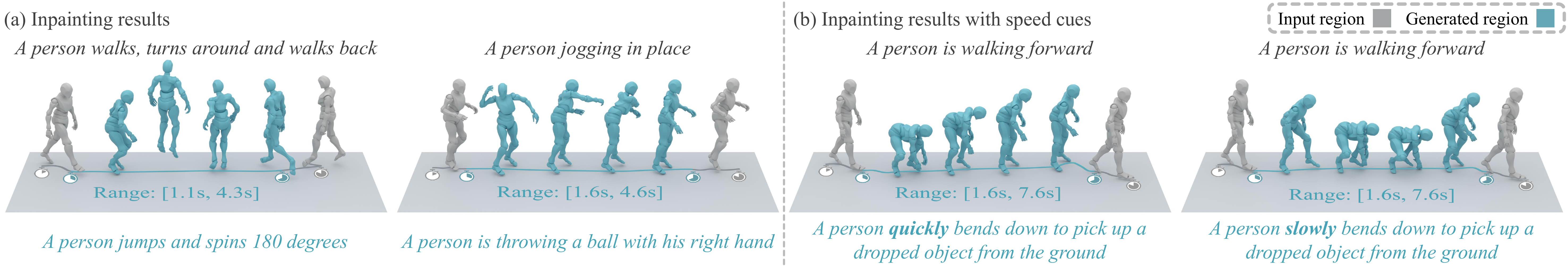}
    \caption{Temporal inpainting with KATok. (a) KATok completes the masked interval with diverse motions that follow the given text descriptions. (b) Given the same context and target interval, KATok adapts the pacing of the inpainted motion to the speed cue.}
    \label{fig:inpainting}
    \vspace{-10pt}
\end{figure*}

\begin{table}[t]
\centering
\caption{Tokenizer ablations on HumanML3D.}
\label{tab:ablation_tokenizer}
\resizebox{\columnwidth}{!}{%
\begin{tabular}{l cccc}
\toprule
Configuration & rFID $\downarrow$ & MPJPE $\downarrow$ & gFID $\downarrow$ & Top-1 $\uparrow$ \\
\specialrule{\lightrulewidth}{0pt}{0pt}
\rowcolor{gray!20}
\multicolumn{5}{l}{\textbf{\textit{Time Parameterization and Pacing}}} \\
\rowcolor{white}
Time Norm.
& $0.021^{\pm.000}$ & $23.4$ & $0.061^{\pm.002}$ & $0.551^{\pm.002}$ \\
Uniform Pacing
& $0.517^{\pm.002}$ & $76.1$ & $0.358^{\pm .010}$ & $0.521^{\pm .003}$ \\
Shuffle Pacing
& $0.232^{\pm.003}$ &$77.7$ & $0.185^{\pm.006}$ & $0.529^{\pm.004}$ \\
\rowcolor{gray!20}
\multicolumn{5}{l}{\textbf{\textit{Number of Path Tokens}}} \\
\rowcolor{white}
$K=32$
& $0.023^{\pm.000}$ & 26.6 & $0.062^{\pm.003}$ & $0.547^{\pm.003}$ \\
$K=64$
& $0.013^{\pm.000}$ & $\mathbf{22.5}$ & $0.054^{\pm.003}$ & $0.551^{\pm.003}$ \\
\rowcolor{gray!20}
\multicolumn{5}{l}{\textbf{\textit{Quantization Method}}} \\
\rowcolor{white}
VQ~\cite{vqvae, motiongpt}
& $3.107^{\pm.021}$ & 97.8 & $24.990^{\pm0.077}$ & $0.132^{\pm.002}$ \\
RVQ~\cite{momask, lgtok}
& $0.012^{\pm.000}$ & $34.1$ & $1.515^{\pm.018}$ & $0.478^{\pm.002}$ \\
\rowcolor{myblue}
Ours
& $\mathbf{0.008}^{\pm .000}$ & 28.1 & $\mathbf{0.033}^{\pm .002}$ & $\mathbf{0.552}^{\pm .003}$ \\
\specialrule{\heavyrulewidth}{0pt}{0pt}
\end{tabular}%
}
\vspace{-15pt}
\end{table}

\myparagraph{Temporal Pacing Control.}
Finally, we demonstrate our ability to control pacing independently of content while preserving natural motion dynamics.
With content tokens fixed, we regenerate only the pacing tokens with the pacing module for the target duration, then decode both tokens together.
This lets the pacing module redistribute time over the same motion content.
As shown in Figure~\ref{fig:swap}, linear warping from $T$ to $2T$ uniformly stretches all motion phases, excessively prolonging the airborne phase of a jump.
In contrast, KATok maintains airborne durations comparable to the native motion by allocating more time to grounded phases, while doubling the duration.
These results demonstrate that KATok enables non-uniform temporal pacing that adapts to motion phases, rather than scaling the motion uniformly.

\begin{table}[t]
\centering
\caption{Generator ablations on HumanML3D.}
\label{tab:generator_ablation}
\footnotesize
\setlength{\tabcolsep}{2pt}
\begin{tabular}{l ccc}
\toprule
Configuration & gFID $\downarrow$ & Top-1 $\uparrow$ & MM-Dist $\downarrow$ \\
\specialrule{\lightrulewidth}{0pt}{0.3pt}
\rowcolor{myblue}
Ours
& $\mathbf{0.033}^{\pm.002}$ & $\mathbf{0.552}^{\pm.003}$ & $2.935^{\pm.007}$ \\
\Lbranch w/o Path Conditioning
& $0.067^{\pm.004}$ & $0.543^{\pm.003}$ & $2.963^{\pm.009}$ \\
\Lbranch w/o Autoregressive Pacing
& $0.036^{\pm.002}$ & $0.551^{\pm.003}$ & $\mathbf{2.934}^{\pm.007}$ \\
\Lbranch w/o Text Adapter
& $0.037^{\pm.002}$ & $0.550^{\pm.003}$ & $2.938^{\pm.007}$ \\
\specialrule{\heavyrulewidth}{0pt}{\belowrulesep}
\end{tabular}%
\vspace{-5pt}
\end{table}


\begin{table}[t]
\centering
\caption{Tokenizer replacement on HumanML3D. We replace the original tokenizers of ScaMo and MoMask with KATok.}
\label{tab:tokenizer_replacement}
\resizebox{\columnwidth}{!}{%
\begin{tabular}{l ccccc}
\toprule
\multirow{2}{*}{Method} & \multicolumn{2}{c}{Reconstruction} & \multicolumn{3}{c}{Generation} \\
\cmidrule(lr){2-3} \cmidrule(lr){4-6}
 & rFID $\downarrow$ & MPJPE $\downarrow$ & gFID $\downarrow$ & Top-1 $\uparrow$ & MM-Dist $\downarrow$ \\
\midrule
ScaMo
& $0.174^{\pm .002}$ & $56.3$ & $10.735^{\pm .105}$ & $0.121^{\pm .002}$ & $6.908^{\pm .014}$ \\
\rowcolor{myblue}
\Lbranch w/ KATok
& $\mathbf{0.008}^{\pm .000}$ & $\mathbf{26.0}$ & $\mathbf{2.915}^{\pm .034}$ & $\mathbf{0.218}^{\pm .002}$ & $\mathbf{5.252}^{\pm .012}$ \\
\specialrule{\lightrulewidth}{0pt}{0pt}
MoMask
& $0.029^{\pm .001}$ & $\mathbf{31.5}$ & $0.116^{\pm .006}$ & $0.490^{\pm .004}$ & $3.353^{\pm .010}$ \\
\rowcolor{myblue}
\Lbranch w/ KATok
& $\mathbf{0.020}^{\pm .000}$ & $34.3$ & $\mathbf{0.088}^{\pm .004}$ & $\mathbf{0.520}^{\pm .003}$ & $\mathbf{3.172}^{\pm .009}$ \\
\specialrule{\heavyrulewidth}{0pt}{\belowrulesep}
\end{tabular}%
}
\vspace{-10pt}
\end{table}

\subsection{Ablation Studies}
\label{sec:ablation}
\myparagraph{Tokenizer Ablations.}
We ablate three components of our tokenizer, as shown in Table~\ref{tab:ablation_tokenizer}.
First, replacing arc-length parameterization with normalized time degrades reconstruction fidelity, while uniform and shuffled pacing substantially worsen performance, showing the importance of explicitly modeling temporal pacing.
Second, we examine the number of content tokens $K$. 
Although $K\!=\!64$ achieves lower MPJPE, our $K\!=\!48$ yields better rFID and gFID, indicating that higher token resolution does not necessarily improve quality.
Finally, we compare FSQ~\cite{fsq} with VQ-VAE~\cite{vqvae,motiongpt} and RVQ-VAE~\cite{momask,lgtok}.
FSQ achieves the lowest rFID and gFID, along with lower MPJPE, demonstrating its effectiveness in motion tokenization.

\myparagraph{Generator Ablations.}
We evaluate three key components of our generator, as shown in Table~\ref{tab:generator_ablation}.
Removing path conditioning forces the pacing module to rely solely on text and duration, nearly doubling gFID and highlighting the importance of conditioning pacing on motion content.
Replacing autoregressive pacing with independent token prediction slightly increases gFID, suggesting the benefit of modeling temporal dependencies.
Finally, removing the text adapter from the decoder leads to a modest performance drop, indicating that additional text conditioning provides complementary improvements.

\myparagraph{Tokenizer Replacement.}
To evaluate the transferability of KATok, we replace the original tokenizers of ScaMo~\cite{scamo} and MoMask~\cite{momask}, which employ FSQ and RVQ, respectively.
As shown in Table~\ref{tab:tokenizer_replacement}, KATok consistently improves generation quality and text-motion alignment across both frameworks.
It also substantially improves reconstruction performance in ScaMo, while achieving lower rFID with a slight increase in MPJPE for MoMask.
These results demonstrate the effectiveness of our content tokens and pacing tokens across different motion generation frameworks.

\subsection{Application: Temporal Inpainting}
To demonstrate the downstream capabilities of KATok, we apply it to temporal inpainting.
Given a motion sequence with a masked interval and a text description, KATok completes the missing motion according to the description without additional training.
As shown in Figure~\ref{fig:inpainting}(a), KATok generates diverse motions that align with the given text descriptions.
Furthermore, Figure~\ref{fig:inpainting}(b) shows that KATok adapts the pacing of the inpainted motion to different speed cues while preserving the same target interval.
Further results can be found in the Supp.~E.4.

\section{Conclusion}
We present KATok, a motion tokenization approach that decouples motion content from temporal pacing.
Detached from execution speed, content tokens align more closely with the underlying movement, while separate pacing tokens preserve how the motion unfolds in time.
KATok improves reconstruction fidelity over prior tokenizers, and a text-conditioned generator built on it achieves state-of-the-art motion quality and text-motion alignment.
These results show that separating content from pacing is a key factor for generation as well as reconstruction.
\section*{LLM Usage Statement}
OpenAI ChatGPT and Anthropic Claude were used to assist with code implementation, English language editing, clarity, and organization of the manuscript. All scientific ideas, experimental results, analyses, and conclusions were developed and verified by the authors.
{
    \small
    \bibliographystyle{ieeenat_fullname}
    \bibliography{main}
}
\clearpage
\setcounter{page}{1}
\maketitlesupplementary

\setcounter{section}{0}

\appendix
\begingroup
\renewcommand{\numberline}[1]{#1\hspace{1em}}
\tableofcontents
\endgroup

\section{Limitations and Future Work}
\label{sec:supp_limitations}
Despite its strong overall performance, KATok has several limitations.
First, arc-length parametrization allocates content tokens by how far the pose moves, not by how long it takes. Following the standard representation~\cite{humanml3d, mardm}, the pose is rotation-invariant, and the body's facing direction is encoded in the root path. A spin with a held posture therefore changes the facing direction but not the pose.
As a result, the entire rotation is compressed into a narrow arc-length interval, appearing as a sharp change in the root path. Part of the turn can be lost both in encoding this step and in spreading it back over the dwell frames. Consistent with this, text-generated spins are often unstable and fall short of a specified angle.

Second, pacing is a single time warp shared by the whole body. When a prompt gives different body parts different speeds, such as a quick walk with a slow wave, pacing cannot satisfy both, and the relative tempo has to come from the content tokens, which KATok fails to model accurately. Pacing is therefore not guaranteed to respect per-part dynamics or speed cues, whether it is generated or specified by the user.

Third, as with other masked generators~\cite{momask}, our Multimodality is lower than that of diffusion and autoregressive baselines. Confidence-based unmasking under strong guidance commits to the most likely symbols early, which favors fidelity over variety. The Gumbel noise added to the confidence scores recovers part of this diversity, but the trade-off remains.
Finally, a textual speed cue can be realized in several ways, such as faster execution, shorter pauses, or a reduced range of motion, and no established metric captures all of them. We therefore assess timing control qualitatively.

Future work includes content codes whose budget scales with the amount of motion rather than its duration, per-joint pacing, and a quantitative benchmark for timing control that separates the different ways a speed cue can be realized.

\section{Additional Details of KATok}
\label{sec:supp_katok}
\subsection{Arc-Length Reparametrization}
\label{sec:supp_arclength}
\noindent \textbf{Arc-length.}
The arc-length parameterization is computed from the pose $\mathbf{p}_t\in\mathbb{R}^{64}$, comprising the root height and 21 root-relative joint positions.
We use unnormalized joint coordinates in meters to measure kinematic progress on a consistent physical scale, excluding root velocities that depend on temporal pacing.
For motions with non-zero cumulative arc length $s_T$, the normalized arc-length coordinate is obtained as in Equation~(1) of the main paper.
However, when the pose remains constant throughout the sequence, $s_T=0$ makes this normalization undefined.
We therefore handle static motions by assigning uniformly spaced coordinates:
\begin{equation}
\small
  a_t =
  \begin{cases}
    s_t / s_T, & s_T > 0,\\[2pt]
    (t-1)/(T-1), & s_T = 0.
  \end{cases}
  \label{eq:supp_arclength}
\end{equation}
Note that static intervals collapse to a single point along the pose path,
while their temporal duration is preserved by the pacing tokens.

\noindent \textbf{Uniform Resampling.}
To represent motion content independently of execution speed, we uniformly sample the pose and root trajectories along the normalized arc-length domain.
For each sampling point $\alpha^{(i)}$, we identify consecutive frames satisfying $a_t \le \alpha^{(i)} \le a_{t+1}$ and interpolate their motion features as
\begin{equation}
\small
  \mathbf{x}^{(i)} = (1-\mu)\,[\mathbf{p}_t;\bm{\rho}_t] + \mu\,[\mathbf{p}_{t+1};\bm{\rho}_{t+1}],
  \quad
  \mu = \frac{\alpha^{(i)}-a_t}{a_{t+1}-a_t}.
\end{equation}
The root coordinates $\bm\rho_t\in\mathbb{R}^3$ comprise the accumulated yaw and ground-plane position, obtained by integrating the root velocities $\mathbf{v}_t$.
Unlike frame-wise velocities, these coordinates represent the spatial trajectory rather than its temporal progression.
The resulting samples correspond to $\mathbf{x}^{(i)}=[\bm\pi(\alpha^{(i)});\bm\rho(\alpha^{(i)})]$, as defined in the main paper.
Both pose and root coordinates are standardized using training-set statistics.


\noindent \textbf{Encoder.}
Each motion sample $\mathbf x^{(i)}$ is linearly projected into the hidden dimension and augmented with a Fourier Positional Embedding (FPE) of its arc-length coordinate:
\begin{equation}
\small
  \mathrm{FPE}(a) = \big[\sin(2\pi f_j a),\ \cos(2\pi f_j a)\big]_{j=1}^{32},
  \label{eq:supp_fourier}
\end{equation}
where the frequencies $f_j$ are logarithmically spaced from $0.5$ to $64$ cycles over $[0,1]$.
The Fourier features are further projected through a linear layer before being added to the motion embeddings.
We use $K$ learnable queries, each augmented with a learned index embedding.
The encoder $\mathcal{E}$ jointly processes the 64 motion tokens and $K$ queries using pre-norm Transformer blocks with a structured attention mask.
Specifically, input tokens attend causally to preceding input tokens without attending to queries, while each query $k$ attends to all input tokens and preceding queries, including itself.
The resulting query representations are normalized using layer normalization followed by $\ell_2$ normalization, yielding the content latents $\tilde{\mathbf c}_{1:K}$.
Each latent $\tilde{\mathbf c}_k$ is projected into $N$ scalars, which are bounded using $\tanh$ and discretized into $L$ levels through FSQ~\cite{fsq} with a straight-through estimator.
The quantized representations are then projected back into the hidden dimension for decoding.

\subsection{Pacing Tokens}
\label{sec:supp_pacing}
To represent how time is allocated along the motion path, we divide the normalized arc-length domain $[0,1]$ into $K$ uniform intervals.
For each interval $k$, the number of assigned frames is computed as
\begin{equation}
\small
  d_k = \big|\{\,t \in \{1,\ldots,T\} : \min(\lfloor K a_t \rfloor + 1,\ K) = k \,\}\big|,
\end{equation}
where the final frame ($a_T=1$) is assigned to the last interval, ensuring $\sum_k d_k=T$.
A zero count indicates that the interval is traversed between consecutive frames, while larger counts correspond to slower progression or prolonged holds.

We quantize each $d_k$ into a pacing token $\mathbf{b}_k=q_{\mathrm{pace}}(d_k)$ using 20 predefined bins.
Specifically, counts from 0 to 16 are represented individually, while larger counts are grouped into three bins covering 17--23, 24--35, and 36 or more frames.
This design preserves exact frame counts for short intervals while accommodating infrequent long holds with coarser quantization.
Each bin $j$ is associated with a representative count $\bar{d}_j$, computed as the mean of the assigned frame counts from $3{,}000$ training clips. Since pacing tokens are indexed by arc-length rather than time, variations in $\mathbf{b}_k$ locally alter the duration of the corresponding motion phase.
Although subsequent phases shift temporally, the underlying content-token sequence remains unchanged.


\subsection{Motion Decoding}
\label{sec:supp_decoding}
\noindent \textbf{Pacing Recovery.}
Given pacing tokens $\mathbf{b}_{1:K}$ and the target duration $T$, we recover the representative frame counts $\bar{d}_{\mathbf{b}_k}$ and normalize them to match the target frame range:
\begin{equation}
\small
  \tilde{d}_k = \frac{\bar{d}_{\mathbf{b}_k}\,(T-1)}{\sum_{j=1}^{K} \bar{d}_{\mathbf{b}_j}}.
  \label{eq:supp_pacing_counts}
\end{equation}
The normalized counts remain continuous, avoiding rounding errors while preserving zero-count intervals.
Using the cumulative frame counts $B_k=\sum_{j=1}^{k}\tilde{d}_j$ with $B_0=0$, we construct a piecewise-linear pacing map as
\begin{equation}
\small
  \hat{\gamma}(t) = \frac{1}{K}\Big(k-1+\frac{(t-1)-B_{k-1}}{\tilde{d}_k}\Big),
  \quad B_{k-1}\le t-1 < B_k .
  \label{eq:supp_gamma}
\end{equation}
Intervals with $\tilde{d}_k=0$ are skipped, and the final endpoint is set to its left-hand limit, ensuring that the interpolation remains well-defined.
We then apply an affine rescaling to $\hat{a}_t=\hat{\gamma}(t)$ to enforce $\hat{a}_1=0$ and $\hat{a}_T=1$, accounting for potential zero counts at the boundary intervals.
If all representative counts are zero, we instead use the uniform pacing map $\hat{a}_t=(t-1)/(T-1)$.

\noindent \textbf{Rate Features.}
While the recovered pacing map specifies the position along the motion path, reconstructing frame-wise root velocities also requires the local rate of progression.
Since root velocities represent per-frame displacements, they depend on the path derivative scaled by the local rate.
We set $\hat{r}_T=\hat{r}_{T-1}$ and provide the decoder with two rate features per frame:
\begin{equation}
\small
  \eta_t = \big[\log(\hat{r}_t/\bar{r}),\ \log \bar{r} + \kappa\big],
\end{equation}
where the ratio is clamped to $[0.05,20]$ and $\kappa=4.5$ centers the second component.
The first component captures relative local pacing, remaining invariant to uniform changes in execution speed.
The second encodes the overall pacing rate, which is inversely related to motion duration since $\bar{r}\approx 1/T$.


\noindent \textbf{Reconstruction Module.}
To reconstruct motion from the content tokens and recovered pacing information, we construct frame-wise queries by combining a shared learnable embedding with the arc-length coordinates and rate features:
\begin{equation}
\small
q_t = q_0 + W_a\,\mathrm{FPE}(\hat{a}_t) + W_r\,\eta_t,
\end{equation}
where $q_0$ is a learned base query shared by all frames, with $W_a$ and $W_r$ denoting learned linear projections to the hidden width.
The reconstruction module $\mathcal{D}_{\mathrm{recon}}$ consists of Transformer blocks with pre-layer normalization, employing causal self-attention over frame queries and cross-attention to a memory of $K$ dequantized content tokens and an initial-pose token (Sec.~\ref{sec:supp_tok_training}).
The resulting hidden states are passed through a final layer normalization and linear projection to reconstruct each frame $\hat{\mathbf x}_t$.
Since frame queries do not directly depend on absolute frame indices, the same content tokens can be decoded with different pacing maps and sequence lengths.


\subsection{Tokenizer Training}
\label{sec:supp_tok_training}
In this section, we provide additional training details for the motion tokenizer introduced in Sec.~3.1 of the main paper.
The encoder, quantizer, and reconstruction module are jointly optimized using the following objective:
\begin{equation}
\small
\mathcal{L}_{\mathrm{tok}} =
\underbrace{
\mathcal{L}_{\mathrm{feat}} + \mathcal{L}_{\mathrm{joint}}
}_{\text{Reconstruction}}
+
\underbrace{
\lambda_{\mathrm{tv}}\mathcal{L}_{\mathrm{tv}}
+ \lambda_{\mathrm{div}}\mathcal{L}_{\mathrm{div}}
}_{\text{Regularization}}.
\end{equation}
We set $\lambda_{\mathrm{tv}}=0.001$ and $\lambda_{\mathrm{div}}=0.1$.
During training, the decoder uses the exact arc-length coordinates $\{a_t\}_{t=1}^{T}$ computed from the input motion, while pacing tokens $\mathbf{b}_{1:K}$ are introduced only at inference without additional fine-tuning.

\noindent \textbf{Reconstruction Terms.}
The feature reconstruction loss $\mathcal{L}_{\mathrm{feat}}$ computes the mean squared error (MSE) on standardized motion features, with separate weights for root velocities, root height, and joint positions (Table~\ref{tab:hparam_tokenizer}). With $\bar{\mathbf{x}}_t$ the standardized motion feature and $\lambda_c$ the weight of channel $c$, shared within each group:
\begin{equation}
\small
\mathcal{L}_{\mathrm{feat}}
= \frac{1}{\Omega}\sum_{t\in\mathcal{T}} \omega_t \sum_{c}\lambda_c\,(\hat{\bar{\mathbf{x}}}_{t,c}-\bar{\mathbf{x}}_{t,c})^2,
\end{equation}
where $\hat{\bar{\mathbf{x}}}_{t,c}$ is the standardized prediction.
The joint reconstruction loss $\mathcal{L}_{\mathrm{joint}}$ measures the mean per-joint position error between root-relative joint positions recovered from the predicted and ground-truth motion features
\begin{equation}
\small
\mathcal{L}_{\mathrm{joint}}
= \frac{1}{\Omega}\sum_{t\in\mathcal{T}} \omega_t\,
\frac{1}{J}\sum_{i=1}^{J}
\big\lVert \mathcal{P}_i(\hat{\mathbf{x}}_t)-\mathcal{P}_i(\mathbf{x}_t)\big\rVert_2 ,
\end{equation}
where $\mathcal{P}_i(\mathbf{x}_t) \in \mathbb{R}^3$ is the position of joint $i$ relative to the root recovered from the motion feature $\mathbf{x}_t$, $J$ is the number of joints, and $\mathcal{T}=\{1,\dots,T\}$ from which $1$ is excluded when the initial pose is given. Both losses are weighted across frames by $\omega_t \propto a_{t+1}-a_t$, normalized to have a mean of one per clip and clamped to $[0.1,10]$, and $\Omega=\sum_{t\in\mathcal{T}}\omega_t$ is the sum of these weights.
This weighting reduces the disproportionate contribution of slow or stationary frames, preventing their duration from dominating the reconstruction objective.

\noindent \textbf{Regularization Terms.}
To encourage smooth temporal transitions in decoder attention, we apply a total variation loss~\cite{tvloss} to the cross-attention maps $A_t$ of the final decoder block:
\begin{equation}
\small
  \mathcal{L}_{\mathrm{tv}} =
  \frac{1}{T-1}\sum_{t=1}^{T-1}
  \left\| A_{t+1}-A_t \right\|_1.
\end{equation}
This regularization encourages consecutive frames to attend to content tokens consistently.
We additionally introduce a diversity regularizer to reduce redundancy among content latents by penalizing their pairwise squared cosine similarity:
\begin{equation}
\small
  \mathcal{L}_{\mathrm{div}} =
  \frac{1}{K(K-1)}
  \sum_{j\neq k}
  \big(\tilde{\mathbf c}_j^{\top}\tilde{\mathbf c}_k\big)^2.
\end{equation}

\noindent \textbf{Initial Pose Conditioning.}
During training, we optionally condition the decoder on the initial pose $p_1$ to facilitate learning motion dynamics, using the probability specified in Table~\ref{tab:hparam_tokenizer}.
When provided, $p_1$ is incorporated as an additional memory token, while a learned null token is used otherwise.
We exclude the first frame from the reconstruction loss when initial-pose conditioning is applied.
Importantly, initial-pose conditioning is used only during training.
For all reconstruction and generation experiments, the decoder relies solely on the two token streams and uses the learned null token.

\section{Additional Details of Motion Generation}
\label{sec:supp_generation}
In this section, we describe additional details for the text-conditioned motion generator introduced in Sec. 3.2 of the main paper.

\subsection{Content Module}
\noindent \textbf{Text Conditioning.}
We use a frozen CLIP text encoder~\cite{clip} to extract a 512-dimensional pooled embedding and up to 40 token-level embeddings of the same dimension.
The pooled embedding is added to each content slot, while the token-level embeddings provide conditioning through cross-attention.
For classifier-free guidance, dropped captions are represented by a learned null embedding.

\noindent \textbf{Input Representation and Prediction.}
The content module operates on $K$ slots, each containing $N$ discrete symbols.
Each slot is represented by concatenated one-hot symbol encodings, with masked symbols replaced by zero vectors.
We separately project the symbol encodings and their binary mask pattern, allowing individual symbols within a slot to remain visible.
Learned slot embeddings and a linear projection of the standardized $\log T$ are further added to the input representations.
The module employs Transformer blocks with bidirectional self-attention across slots and cross-attention to text tokens.
A final prediction head outputs $N \times L$ logits for each slot.

\noindent \textbf{Masking Strategy.}
We apply masking at the symbol level across all $KN=960$ symbols rather than masking entire slots.
The masking ratio is sampled as $\cos(\pi r/2)$, where $r\sim\mathcal{U}(0,1)$, and the corresponding number of symbols is selected uniformly at random.
Additionally, with probability 0.15, all symbols are masked.

\subsection{Pacing Module}
To condition temporal pacing on the generated motion content, we reuse the representations from the content module.
Specifically, we run the content module with all symbols visible and extract the final hidden state $h_k$ for each slot.
The input to the pacing module combines a linear projection of $h_k$, an embedding of the preceding pacing token $b_{k-1}$ (or a start token for $k=1$), a learned slot embedding, and a linear projection of the frame-budget features:
\begin{equation}
\small
  \beta_k = \Big[\frac{S_k}{T},\ \frac{T-S_k}{T},\ \frac{T}{200},\ \frac{S_k}{200}\Big],
  \quad S_k=\sum_{j<k}\bar{d}_{b_j},
\end{equation}
where $S_k$ is the cumulative representative frame count of preceding slots.
These features provide the allocated and remaining frame budgets relative to the target duration.
A causal Transformer predicts 20 pacing-token logits per slot.
We train the module using teacher forcing with ground-truth pacing tokens, while gradients from $\mathcal{L}_{\mathrm{pace}}$ also update the content module.
For the ``w/o Path Conditioning'' ablation (Table~7 of the main paper), we zero out the content-symbol inputs, leaving $h_k$ conditioned only on text and duration.

\subsection{Training}
During training, we dynamically tokenize motion sequences using the frozen tokenizer for both the content and pacing modules.
At each iteration, we randomly crop a window spanning 85--100\% of the original sequence and uniformly sample one of its associated captions.
Since content tokens represent the entire motion, temporal cropping can produce different token sequences, providing data augmentation for the generator.
Pacing targets are computed from the same cropped sequence to maintain consistency between content and timing.
We apply caption dropout with a probability of 0.1 in both training stages.

\subsection{Text Adapter}
Since the reconstruction decoder is trained without text conditioning, we employ a lightweight text adapter to refine the reconstructed motion through a residual connection:
\begin{equation}
\small
  \hat{\mathbf{x}}_t \leftarrow \hat{\mathbf{x}}_t + W_o\,\mathrm{MLP}\big(\mathrm{LN}(W_h g_t + W_\tau \tau_{\mathrm{pool}})\big),
\end{equation}
where $W_h$ and $W_\tau$ are learned linear projections of the hidden state $g_t$ and the pooled text embedding $\tau_{\mathrm{pool}}$ to the adapter width, $g_t$ is the final hidden state of $\mathcal{D}_{\mathrm{recon}}$ at frame $t$, $\tau_{\mathrm{pool}}$ denotes the pooled text embedding, $W_o$ is a zero-initialized linear layer that maps back to the motion feature dimension, and $\mathrm{LN}$ represents layer normalization.
We initialize the output projection $W_o$ to zero, allowing the adapter to initially preserve the original decoder output.
The adapter is trained using ground-truth tokens with the tokenizer frozen and the null initial-pose token.
We optimize a frame-weighted smooth-$\ell_1$ loss on standardized motion features, using the weights $\omega_t$ defined in Sec.~\ref{sec:supp_tok_training}, together with a small regularization term penalizing the squared residual.


\subsection{Sampling}
\label{sec:supp_sampling}
\noindent \textbf{Content Tokens.}
We use confidence-based iterative unmasking~\cite{maskgit} to generate content tokens from a fully masked sequence.
At each of the $R$ sampling rounds, we compute classifier-free guided logits $z=z_{\varnothing}+\lambda_g(z_{\tau}-z_{\varnothing})$ where $z_{\tau}$ and $z_{\varnothing}$ are the logits predicted by the content module with the text features $\tau$ and with the learned null embedding, respectively. We sample candidate tokens for all remaining masked symbols.
To determine which candidates to commit, we compute a Gumbel-perturbed confidence score $\psi_{k,n}$ for each masked symbol $c_{k,n}$ at round $m$:
\begin{equation}
\small
\psi_{k,n} = \log \zeta_{k,n} + g_m\,\xi_{k,n},
\quad
\left\{
\begin{aligned}
\xi_{k,n} &\sim \mathrm{Gumbel}(0,1),\\
g_m &= g_0\Big(1-\frac{m-1}{R-1}\Big),
\end{aligned}
\right.
\end{equation}
where $\zeta_{k,n}$ denotes the predicted probability of the sampled candidate, and $g_m$ controls the noise strength.
We progressively commit the highest-scoring candidates, leaving $\lceil KN\cos(\pi m/2R)\rceil$ symbols masked after round $m$.
The final round commits all remaining symbols, and committed symbols are never revised.
Gumbel perturbations affect only the commitment order without altering the candidate sampling distribution.


\noindent \textbf{Pacing Tokens.}
Given the generated content tokens, we autoregressively sample pacing tokens with a separate classifier-free guidance scale.
The unconditional branch uses a learned null embedding in place of the text condition.
Since the sampled pacing tokens may produce a total frame count that differs from the target duration $T$, we apply a resampling strategy.
If the relative discrepancy $|\sum_k \bar{d}_{b_k}-T|/T$ exceeds 15\%, we resample the pacing tokens up to four times in total and retain the sequence with the smallest discrepancy.
The remaining discrepancy is handled by the pacing rescaling described in Sec.~\ref{sec:supp_decoding}.

\section{Experimental Details}
\label{sec:supp_exp}
\subsection{Hyperparameter Settings}
\label{sec:supp_hparams}
We report the configurations of the models used in the main paper.
The tokenizer is summarized in Table~\ref{tab:hparam_tokenizer}, and the generator in Tables~\ref{tab:hparam_generator} and~\ref{tab:hparam_inference}.
Unless a row lists two values, HumanML3D~\cite{humanml3d} and Motion-X~\cite{motionx} share the same setting.

\begin{table}[t]
\centering
\caption{Tokenizer hyperparameters for motion reconstruction.}
\label{tab:hparam_tokenizer}
\footnotesize
\setlength{\tabcolsep}{7pt}
\begin{tabular}{l cc}
\toprule
Hyperparameter & HumanML3D & Motion-X \\
\specialrule{\lightrulewidth}{0pt}{0pt}
\rowcolor{gray!20}
\multicolumn{3}{l}{\textbf{\textit{Architecture}}} \\
\rowcolor{white}
Motion feature dimension & \multicolumn{2}{c}{67} \\
Arc-length samples & \multicolumn{2}{c}{64} \\
Content tokens $K$ & \multicolumn{2}{c}{48} \\
FSQ dimensions $N$ / levels $L$ & \multicolumn{2}{c}{20 / 4} \\
Pacing bins & \multicolumn{2}{c}{20} \\
Encoder / decoder layers & \multicolumn{2}{c}{6 / 8} \\
Hidden width / attention heads & \multicolumn{2}{c}{384 / 8} \\
MLP ratio & \multicolumn{2}{c}{4} \\
Fourier bands (frequency range) & \multicolumn{2}{c}{32 ($0.5$--$64$)} \\
Parameters & \multicolumn{2}{c}{29.8M} \\
\rowcolor{gray!20}
\multicolumn{3}{l}{\textbf{\textit{Optimization}}} \\
\rowcolor{white}
Optimizer & \multicolumn{2}{c}{AdamW, $(\beta_1,\beta_2)=(0.9,0.95)$} \\
Learning rate & \multicolumn{2}{c}{$5\times10^{-4}$} \\
Schedule & \multicolumn{2}{c}{500-step warmup, cosine decay} \\
Weight decay & \multicolumn{2}{c}{0.01} \\
Batch size & \multicolumn{2}{c}{256} \\
Gradient clipping & \multicolumn{2}{c}{1.0} \\
Dropout & \multicolumn{2}{c}{0.0} \\
Training steps & 40k & 120k \\
Clip length (frames) & \multicolumn{2}{c}{40--196} \\
Initial-pose probability & 0.5 & 0.1 \\
\rowcolor{gray!20}
\multicolumn{3}{l}{\textbf{\textit{Loss weights}}} \\
\rowcolor{white}
Feature MSE: joint positions & \multicolumn{2}{c}{1.0} \\
Feature MSE: root velocities & \multicolumn{2}{c}{0.25} \\
Feature MSE: root height & \multicolumn{2}{c}{0.063} \\
Root-relative joint position & \multicolumn{2}{c}{1.0} \\
Attention total variation $\lambda_{\mathrm{tv}}$ & \multicolumn{2}{c}{$10^{-3}$} \\
Query diversity $\lambda_{\mathrm{div}}$ & \multicolumn{2}{c}{0.1} \\
\specialrule{\heavyrulewidth}{0pt}{0pt}
\end{tabular}
\end{table}

\noindent \textbf{Motion Reconstruction.}
The tokenizer has the same architecture on both datasets.
Each content token consists of $N\!=\!20$ FSQ scalars with $L\!=\!4$ levels, so a motion is represented by $KN = 960$ symbols regardless of its duration.
We optimize with AdamW~\cite{adamw}, linearly warming up the learning rate and then decaying it to zero with a cosine schedule.
We follow the Motion-X protocol of LG-Tok~\cite{lgtok}.
The benchmark keeps motion--text pairs of 40 to 199 frames under the official 80/5/15 training, validation, and test split, and the generator is trained and evaluated on this in-distribution set only.
Clips of 200 frames or longer, which this filter would otherwise leave unused, serve as out-of-distribution (OOD) data for the tokenizer.
Each is scanned with a 200-frame sliding window, and every tokenizer batch contains both OOD windows and in-distribution clips.

\begin{table}[t]
\centering
\caption{Generator hyperparameters for text-to-motion generation.}
\label{tab:hparam_generator}
\footnotesize
\setlength{\tabcolsep}{1.2pt}
\begin{tabular}{l cc}
\toprule
Hyperparameter & HumanML3D & Motion-X \\
\specialrule{\lightrulewidth}{0pt}{0pt}
\rowcolor{gray!20}
\multicolumn{3}{l}{\textbf{\textit{Architecture}}} \\
\rowcolor{white}
Text encoder & \multicolumn{2}{c}{CLIP text encoder (ViT-B/32, frozen)} \\
Content module: layers / width / heads & \multicolumn{2}{c}{16 / 640 / 8} \\
Pacing module: layers / width / heads & \multicolumn{2}{c}{4 / 256 / 4} \\
MLP ratio / dropout & \multicolumn{2}{c}{4 / 0.1} \\
Parameters (content + pacing) & \multicolumn{2}{c}{105.9M + 3.3M} \\
\rowcolor{gray!20}
\multicolumn{3}{l}{\textbf{\textit{Shared optimization}}} \\
\rowcolor{white}
Optimizer & \multicolumn{2}{c}{AdamW, $(\beta_1,\beta_2)=(0.9,0.96)$} \\
Weight decay & \multicolumn{2}{c}{0.01} \\
Batch size & \multicolumn{2}{c}{128} \\
Gradient clipping & \multicolumn{2}{c}{1.0} \\
EMA decay & \multicolumn{2}{c}{0.999} \\
Text dropout probability & \multicolumn{2}{c}{0.1} \\
Full-mask probability & \multicolumn{2}{c}{0.15} \\
Crop ratio & \multicolumn{2}{c}{0.85--1.0} \\
Clip length (frames) & 40--196 & 40--199 \\
\rowcolor{gray!20}
\multicolumn{3}{l}{\textbf{\textit{Stage 1: content pre-training}}} \\
\rowcolor{white}
Learning rate & \multicolumn{2}{c}{$3\times10^{-4}$} \\
Maximum steps & \multicolumn{2}{c}{60k} \\
Early-stopping patience & \multicolumn{2}{c}{12 evaluations (every 1k steps)} \\
Steps trained & 43k & 31k \\
\rowcolor{gray!20}
\multicolumn{3}{l}{\textbf{\textit{Stage 2: joint fine-tuning}}} \\
\rowcolor{white}
Learning rate (content module) & \multicolumn{2}{c}{$5\times10^{-4}$} \\
Learning rate (pacing module) & \multicolumn{2}{c}{$1\times10^{-4}$} \\
Pacing loss weight $\lambda_d$ & \multicolumn{2}{c}{0.05} \\
Training steps & 8k & 16k \\
Selected checkpoint & 4k & 12k \\
\rowcolor{gray!20}
\multicolumn{3}{l}{\textbf{\textit{Text adapter}}} \\
\rowcolor{white}
Hidden width & \multicolumn{2}{c}{192} \\
Optimizer & \multicolumn{2}{c}{AdamW} \\
Learning rate / weight decay & \multicolumn{2}{c}{$2\times10^{-4}$ / 0.01} \\
Batch size & \multicolumn{2}{c}{64} \\
Training steps & \multicolumn{2}{c}{15k} \\
Smooth-$\ell_1$ threshold & \multicolumn{2}{c}{0.2} \\
Residual penalty weight & \multicolumn{2}{c}{$10^{-3}$} \\
\specialrule{\heavyrulewidth}{0pt}{0pt}
\end{tabular}
\end{table}

\noindent \textbf{Text-to-Motion Generation.}
Both training stages use a constant learning rate, mixed-precision training, and an exponential moving average of the weights, which we use for evaluation.
In the first stage, we train the content module with $\mathcal{L}_{\mathrm{content}}$ and stop when the validation loss at a fixed masking ratio of 0.5 has not improved for 12 consecutive evaluations.
In the second stage, we initialize the content module from the best pre-trained checkpoint and fine-tune it together with the newly added pacing module using $\mathcal{L}_{\mathrm{gen}}$, with a separate learning rate for each module.
The text adapter is trained on top of the frozen tokenizer, and we keep the checkpoint with the lowest validation loss.

\begin{table}[t]
\centering
\caption{Inference hyperparameters for text-to-motion generation.}
\label{tab:hparam_inference}
\footnotesize
\setlength{\tabcolsep}{6.4pt}
\begin{tabular}{l cc}
\toprule
Hyperparameter & HumanML3D & Motion-X \\
\specialrule{\lightrulewidth}{0pt}{0pt}
\rowcolor{gray!20}
\multicolumn{3}{l}{\textbf{\textit{Content tokens}}} \\
\rowcolor{white}
Unmasking rounds $R$ & \multicolumn{2}{c}{8} \\
Unmasking schedule & \multicolumn{2}{c}{cosine} \\
Guidance scale $\lambda_g$ & 7 & 3 \\
Sampling temperature & \multicolumn{2}{c}{1.0} \\
Initial Gumbel noise scale $g_0$ & 2 & 5 \\
\rowcolor{gray!20}
\multicolumn{3}{l}{\textbf{\textit{Pacing tokens}}} \\
\rowcolor{white}
Guidance scale & \multicolumn{2}{c}{2} \\
Sampling temperature & \multicolumn{2}{c}{1.0} \\
Duration tolerance / maximum draws & \multicolumn{2}{c}{15\% / 4} \\
\specialrule{\heavyrulewidth}{0pt}{0pt}
\end{tabular}
\end{table}

\noindent \textbf{Inference.}
Table~\ref{tab:hparam_inference} lists the sampling settings for the procedure in Sec.~\ref{sec:supp_sampling}.
Content symbols are sampled from the guided distribution without top-$k$ or nucleus truncation.

\subsection{Evaluation Metrics}
\label{sec:supp_metrics}
\noindent \textbf{Generation.}
We provide additional details on the generation metrics introduced in the main paper.
\textbf{(i)} \emph{gFID} compares the feature distributions of generated and real motions using a pretrained motion evaluator.
\textbf{(ii)} \emph{R-Precision} measures retrieval accuracy by ranking the similarity between generated motions and their corresponding captions against mismatched captions.
\textbf{(iii)} \emph{MM-Dist} computes the average distance between generated motions and their captions in a shared embedding space.
\textbf{(iv)} \emph{CLIP-Score} measures text-motion similarity using the CLIP-aligned embeddings of~\cite{lgtok}.
\textbf{(v)} \emph{Multimodality} quantifies generation diversity across multiple samples conditioned on the same caption.
For evaluation, we follow~\cite{mardm,lgtok} using pretrained motion and text evaluators.
Specifically, we adopt the evaluator of~\citet{mardm} with 67-dimensional motion inputs for HumanML3D and its 64-dimensional counterpart for KIT-ML.
For Motion-X, we use the evaluator of~\citet{lgtok}.

\begin{table*}[t]
\centering
\caption{\textbf{Comparison with state-of-the-art text-to-motion generation methods.}
\#Tokens reports the number of discrete token positions, with KATok using 48 slots containing 20 four-level code digits each.
\textbf{Bold} and \underline{underlined} indicate the best and second-best results, respectively, excluding real motions.
$\dagger$ indicates our reimplementation results for our motion representation.}
\label{tab:kitml-katok-generation}
\footnotesize
\setlength{\tabcolsep}{7.1pt}
\begin{tabular}{l c ccc c c c c}
\toprule
\multirow{2}{*}{Method} & \multirow{2}{*}{\#Tokens} & \multicolumn{3}{c}{R-Precision $\uparrow$} & \multirow{2}{*}{gFID $\downarrow$} & \multirow{2}{*}{MM-Dist $\downarrow$} & \multirow{2}{*}{MModality $\uparrow$} & \multirow{2}{*}{CLIP-Score $\uparrow$} \\
\cmidrule(lr){3-5}
 & & Top-1 & Top-2 & Top-3 & & & & \\
\midrule
\rowcolor{white}
Real motions & -- & $0.374^{\pm.006}$ & $0.605^{\pm.006}$ & $0.746^{\pm.006}$ & $0.000^{\pm.000}$ & $3.322^{\pm.013}$ & -- & $0.696^{\pm.001}$ \\ \hdashline
MotionDiffuse & -- & $0.344^{\pm.009}$ & $0.536^{\pm.007}$ & $0.658^{\pm.007}$ & $3.845^{\pm.087}$ & $4.167^{\pm.054}$ & $1.774^{\pm.217}$ & $0.626^{\pm.006}$ \\
MLD & -- & $0.351^{\pm.007}$ & $0.536^{\pm.007}$ & $0.658^{\pm.007}$ & $0.492^{\pm.047}$ & $3.746^{\pm.044}$ & $\underline{1.803}^{\pm.164}$ & $0.646^{\pm.006}$ \\
T2M-GPT & 49 & $0.359^{\pm.007}$ & $0.553^{\pm.007}$ & $0.690^{\pm.013}$ & $0.593^{\pm.053}$ & $3.765^{\pm.046}$ & $1.798^{\pm.157}$ & $0.651^{\pm.005}$ \\
ReMoDiffuse & -- & $0.356^{\pm.004}$ & $0.572^{\pm.007}$ & $0.706^{\pm.009}$ & $1.725^{\pm.053}$ & $3.735^{\pm.036}$ & $\mathbf{1.928}^{\pm.127}$ & $0.665^{\pm.005}$ \\
MMM & 49 & $0.363^{\pm.005}$ & $0.569^{\pm.006}$ & $0.724^{\pm.006}$ & $0.478^{\pm.034}$ & $3.629^{\pm.028}$ & $1.455^{\pm.106}$ & $0.660^{\pm.003}$ \\
MoMask & 294 & $0.369^{\pm.005}$ & $0.588^{\pm.005}$ & $0.731^{\pm.005}$ & $0.411^{\pm.026}$ & $3.577^{\pm.021}$ & $1.309^{\pm.058}$ & $0.669^{\pm.002}$ \\
MARDM & -- & $0.387^{\pm.006}$ & $0.610^{\pm.006}$ & $0.749^{\pm.006}$ & $0.242^{\pm.014}$ & $3.374^{\pm.019}$ & $1.312^{\pm.053}$ & $\underline{0.692}^{\pm.002}$ \\
MoSa$^\dagger$ & 236 & $0.374^{\pm.005}$ & $0.598^{\pm.006}$ & $0.734^{\pm.005}$ & $0.277^{\pm.022}$ & $3.492^{\pm.018}$ & $1.510^{\pm.059}$ & $0.687^{\pm.002}$ \\
ScaleMoGen$^\dagger$ & 864 & $0.280^{\pm.015}$ & $0.480^{\pm.015}$ & $0.631^{\pm.017}$ & $3.334^{\pm.161}$ & $4.418^{\pm.048}$ & $1.589^{\pm.173}$ & $0.632^{\pm.003}$ \\
LG-Tok & 236 & $\underline{0.401}^{\pm.006}$ & $\underline{0.626}^{\pm.005}$ & $\underline{0.765}^{\pm.006}$ & $\underline{0.185}^{\pm.008}$ & $\underline{3.270}^{\pm.013}$ & $1.257^{\pm.067}$ & $\mathbf{0.702}^{\pm.002}$ \\
\rowcolor{myblue}
\textbf{KATok (Ours)} & 48 & $\mathbf{0.404}^{\pm.006}$ & $\mathbf{0.636}^{\pm.006}$ & $\mathbf{0.772}^{\pm.006}$ & $\mathbf{0.147}^{\pm.008}$ & $\mathbf{3.183}^{\pm.014}$ & $1.092^{\pm.058}$ & $\mathbf{0.702}^{\pm.001}$ \\
\specialrule{\heavyrulewidth}{0pt}{\belowrulesep}
\end{tabular}
\end{table*}

\noindent \textbf{Reconstruction.}
We assess motion reconstruction using two metrics.
\textbf{(i)} \emph{rFID} is the same Fr\'echet distance~\cite{fid} computed on reconstructed motions.
\textbf{(ii)} \emph{MPJPE} is the mean Euclidean joint error in mm, measured on root-relative joint positions.

\noindent \textbf{Token Swapping.}
Since token swapping involves motions with different temporal pacing, we employ \emph{DTW-MPJPE} to measure joint-level reconstruction errors after temporal alignment.
We first subtract the root position from each frame and compute the pairwise cost as the mean Euclidean distance over 22 joints.
Dynamic time warping (DTW) determines the minimum-cost alignment using diagonal, horizontal, and vertical steps.
We report the accumulated alignment cost normalized by the path length.

\noindent \textbf{Retiming Stability.}
To evaluate the consistency of content representations under temporal variations, we measure stability at both discrete and continuous levels using Symbol Retention Rate (SRR) and Centered Cosine Similarity (CCS).


\textbf{(i)} \emph{SRR} measures the proportion of discrete tokens preserved between independently tokenized reference and retimed motions:
\begin{equation}
\small
\mathrm{SRR} = \frac{100}{M}\sum_{i=1}^{M}
\mathbbm{1}\left[z_i^{\mathrm{ref}}=z_i^{\mathrm{warp}}\right],
\end{equation}
where $z_i^{\mathrm{ref}}$ and $z_i^{\mathrm{warp}}$ denote the corresponding discrete tokens, $M$ is the number of compared tokens, and $\mathbbm{1}$ is the indicator function.
For KATok, each content token is retained only when all $N$ symbols match.
MoSa and LG-Tok are compared at their 236 fixed token positions, while MoMask is aligned to 49 normalized temporal positions across six quantization stages for linear warps.
For sinusoidal warps, all models are compared at their original token positions.


\textbf{(ii)} \emph{CCS} measures the similarity between centered pre-quantization latents of reference and retimed motions:
\begin{equation}
\small
\mathrm{CCS} =
\cos\left(
\mathbf{u}^{\mathrm{ref}}-\boldsymbol{\mu},
\mathbf{u}^{\mathrm{warp}}-\boldsymbol{\mu}
\right),
\end{equation}
where $\mathbf{u}^{\mathrm{ref}}$ and $\mathbf{u}^{\mathrm{warp}}$ denote the flattened pre-quantization latents, $\boldsymbol{\mu}$ is the per-coordinate mean of reference latents across 242 probe clips, and $\cos(\cdot,\cdot)$ denotes cosine similarity.
For MoMask, continuous latents are linearly resampled to 49 normalized temporal positions under linear warps.
Centering removes model-specific offsets that could otherwise inflate similarity scores.


\subsection{Retiming Protocol}
\label{sec:supp_warping}
In this subsection, we provide the experimental details of the content-token stability and content preservation experiments presented in Sec.~4.2 of the main paper.
We describe the temporal warping procedures used to construct motion variants with different execution speeds and pacing patterns.
To ensure consistency between motion trajectories and frame-wise velocities, all temporal warps are applied in joint space rather than directly to motion features.
Specifically, we recover the global joint positions and accumulated root heading, interpolate them at the warped timestamps, and recompute the motion features, including root velocities, from the resulting trajectories.
Each warp is defined by a monotonic mapping $h:[0,1]\to[0,1]$, which maps normalized output time $z$ to the corresponding source time.
For a consistent comparison, the unwarped reference motion is processed through the same pipeline.

\begin{figure*}[t]
    \centering
    \includegraphics[width=\linewidth]{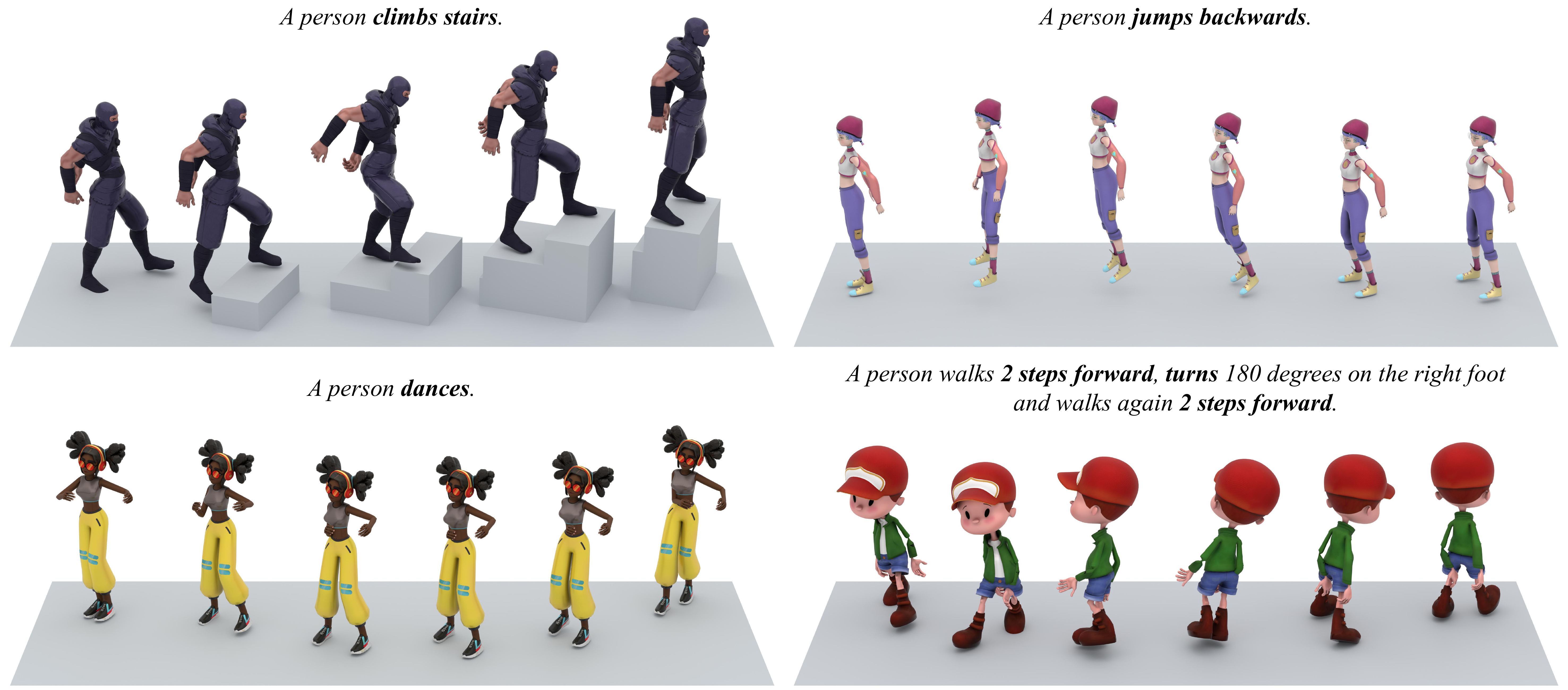}
    \caption{Qualitative results on KIT-ML.}
    \label{fig:suppl_qual_kitml}
\end{figure*}


\noindent \textbf{Linear Warps.}
For the content-token stability experiment in Table~3 of the main paper, we apply linear temporal warps to evaluate the robustness of content representations under different execution speeds.
Given a $T$-frame motion and a speed factor $f$, the retimed duration is computed as
\begin{equation}
\small
T' = 4 \left\lfloor
\frac{\left\lfloor (T-1)/f \right\rceil + 1}{4}
\right\rceil,
\end{equation}
where $\lfloor \cdot \rceil$ denotes rounding to the nearest integer.
We use the identity mapping $h(z)=z$, with $f>1$ producing faster motion and $f<1$ producing slower motion.
The resulting duration is rounded to a multiple of four for all models to satisfy the input-length requirement of MoSa~\cite{mosa}.


\noindent \textbf{Sinusoidal Warps.}
For the nonlinear retiming experiments in Table~3 of the main paper, we apply sinusoidal warps to evaluate content-token stability under varying temporal pacing while preserving the original motion duration.
The temporal mapping is defined as
\begin{equation}
\small
  h(z) = z + \frac{A}{2\pi\nu}\big[\sin(2\pi\nu z+\vartheta)-\sin\vartheta\big],
\end{equation}
where $A\!\in\!\{0.25,0.5,0.75\}$, $\nu\!\in\!\{1,2\}$, 
and $\vartheta\!\in\!\{0,\pi/2\}$ denote the warp amplitude, 
frequency, and phase, respectively.
For each amplitude, we evaluate all four frequency-phase combinations and average the results within each motion clip.


\noindent \textbf{Token Swapping.}
For the content preservation experiment in Table~4 of the main paper, we evaluate whether content tokens remain interchangeable across different pacing conditions.
Each motion is retimed into slow-to-fast (SF) and fast-to-slow (FS) variants while preserving the original duration.
We define the traversal rates at normalized source position $y$ as
\begin{equation}
\small
\left\{
\begin{aligned}
  v_{\mathrm{SF}}(y) &= \sqrt{2}\,\big(\tfrac{3}{4}-\tfrac{1}{4}\cos\pi y\big),\\
  v_{\mathrm{FS}}(y) &= \sqrt{2}\,\big(\tfrac{3}{4}+\tfrac{1}{4}\cos\pi y\big).
\end{aligned}
\right.
\end{equation}
The corresponding temporal warp $h$ is obtained by numerically integrating and inverting the elapsed-time function:
\begin{equation}
\small
  h^{-1}(y) = \int_0^{y}\frac{d\sigma}{v(\sigma)}.
\end{equation}
These rates vary from $\sqrt{2}/2$ to $\sqrt{2}$ for SF and in the reverse direction for FS.
We independently tokenize both variants and compare two decoding configurations.
\emph{Unmixed} uses the original content and pacing tokens of each variant, while \emph{Mixed} preserves its pacing tokens and randomly selects content tokens from either variant at each of the $K$ positions.

\begin{figure*}[t]
    \centering
    \includegraphics[width=\linewidth]{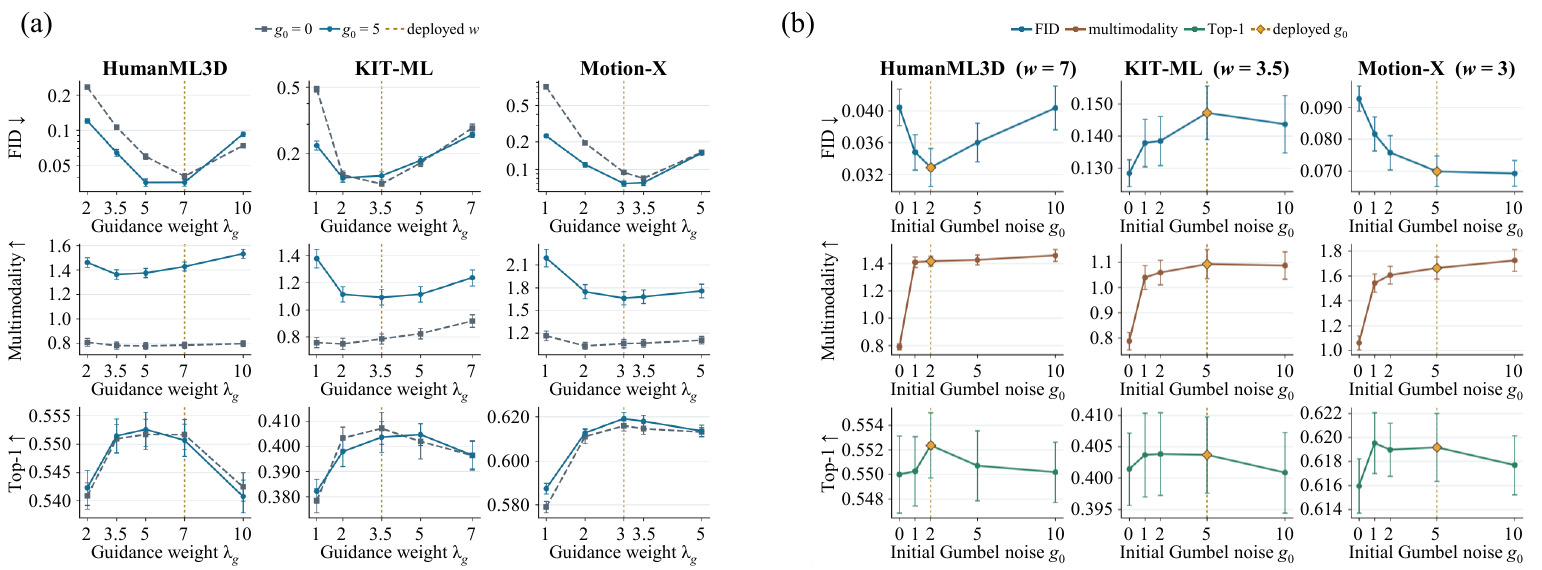}
    \caption{Guidance and noise ablations on HumanML3D, KIT-ML, and Motion-X. (a) FID and Multimodality is plotted against the guidance scale $\lambda_g$ for initial Gumbel noise scales $g_0\!=\!0$ and $g_0\!=\!5$. (b) The noise scale $g_0$ is varied at the selected guidance scales. Points show means over 20 evaluation runs with 95\% confidence intervals. Gold markers indicate the selected settings.}
    \label{fig:guidance_ablation}
\end{figure*}

\subsection{Motion Inpainting}
\label{sec:supp_inpainting}
In this subsection, we provide implementation details of the temporal inpainting approach introduced in Sec.~4.4 of the main paper.
Our approach leverages the frozen tokenizer and generator without additional training.
Since content tokens represent an entire motion sequence rather than individual temporal intervals, directly replacing tokens within a selected interval is not feasible.
Instead, we generate a separate set of \emph{infill} tokens for the missing interval and integrate their decoder representations with those of the observed context.


\noindent \textbf{Context Construction.}
To prevent information leakage from the missing interval $\mathcal{J}=[s,e)$, we replace the withheld frames with interpolated poses derived solely from the observed context.
When observations are available on both sides, we construct a bridge using slope-limited cubic Hermite interpolation between the boundary poses.
For gaps at sequence boundaries (outpainting), we instead extend the nearest observed pose.
The resulting sequence is encoded to obtain the context tokens and corresponding decoder hidden states $H_c^{\ell}$, without accessing the original missing frames.

\noindent \textbf{Infill Generation.}
Given the gap duration $T_g=e-s$ and its text description $\tau$, we generate a separate set of content and pacing tokens using the frozen generator:
\begin{equation}
\small
  c^{g} \sim p_{\theta}(c\mid \tau,T_g),
  \quad
  b^{g} \sim p_{\phi}(b\mid c^{g},\tau,T_g).
\end{equation}
The generated pacing tokens $b^{g}$ define an independent pacing map for the missing interval, allowing the decoder to reconstruct $T_g$ frames with hidden states $H_g^{\ell}$.
This enables the infilled motion to follow its own temporal pacing rather than that of the interpolated context.

\noindent \textbf{Decoder-State Insertion.}
To integrate the generated motion with the observed context, we blend their decoder hidden states using a temporal blending window $w_t$.
The window follows a quintic smoothstep transition over eight frames near each observed boundary of the gap and is set to zero outside $\mathcal{J}$.
After the sixth of eight decoder blocks, we combine the context and infill states as
\begin{equation}
\small
  \widetilde H^{\ell}_t
  = (1-w_t)\,H^{\ell}_{c,t} + w_t\,H^{\ell}_{g,\,t-s},
  \quad \ell=6.
\end{equation}
The remaining two blocks process the full sequence using the infill tokens as cross-attention memory.
To preserve the observed context, we reapply the blending window after each block, restoring the context states outside the gap.
The same window is applied to blend the text-adapter outputs of the context and infill.

\noindent \textbf{Readout and Boundary Constraints.}
To ensure continuity between the generated motion and observed context, we apply additional constraints after decoding.
Specifically, we align the root heading and position at the opposite boundary, adjust bone lengths to match the observed boundary skeleton, and restore the original observed frames.
These constraints are applied only at boundaries adjacent to observed frames during inference, without additional training.

\begin{table}[t]
\centering
\caption{Motion-X generation results after training on the OOD clips. MModality indicates Multimodality.}
\label{tab:motionx-katok-ood-generation}
\footnotesize
\setlength{\tabcolsep}{2.5pt}
\begin{tabular}{l c c c c}
\toprule
Training Data & gFID $\downarrow$ & Top-1 $\uparrow$ & MModality $\uparrow$ & CLIP-Score $\uparrow$ \\
\midrule
Original
& $0.070^{\pm.005}$
& $\mathbf{0.619}^{\pm.003}$
& ${1.663}^{\pm.089}$
& $\mathbf{0.706}^{\pm.000}$ \\
\quad + OOD
& $\mathbf{0.049}^{\pm.004}$
& $0.610^{\pm.003}$
& $\mathbf{1.810}^{\pm.101}$
& $0.698^{\pm.001}$ \\
\bottomrule
\end{tabular}
\end{table}

\begin{figure*}[t]
    \centering
    \includegraphics[width=\linewidth]{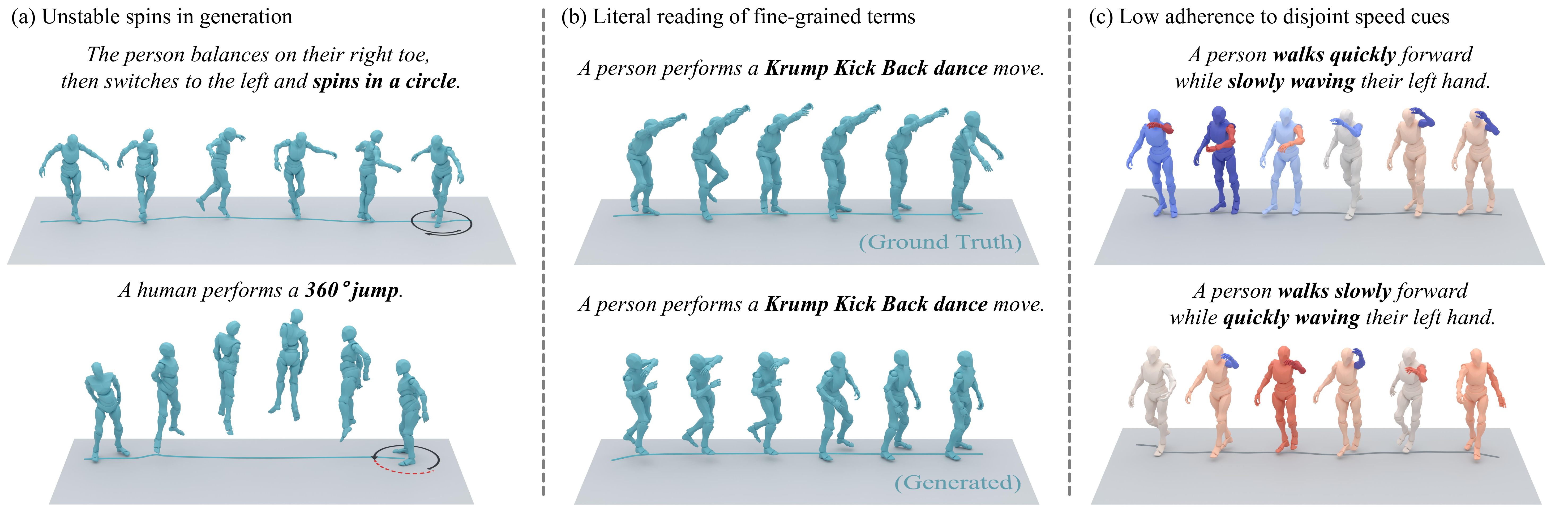}
    \caption{Failure cases of KATok. (a) Generated spins exhibit unstable rotations and fail to reach the specified angle.
(b) Fine-grained motion terminology leads to inaccurate motion generation. (c) Body-part-specific speed cues are not consistently followed.}
    \label{fig:suppl_failure_cases}
\end{figure*}

\begin{figure*}[t]
    \centering
    \includegraphics[width=\linewidth]{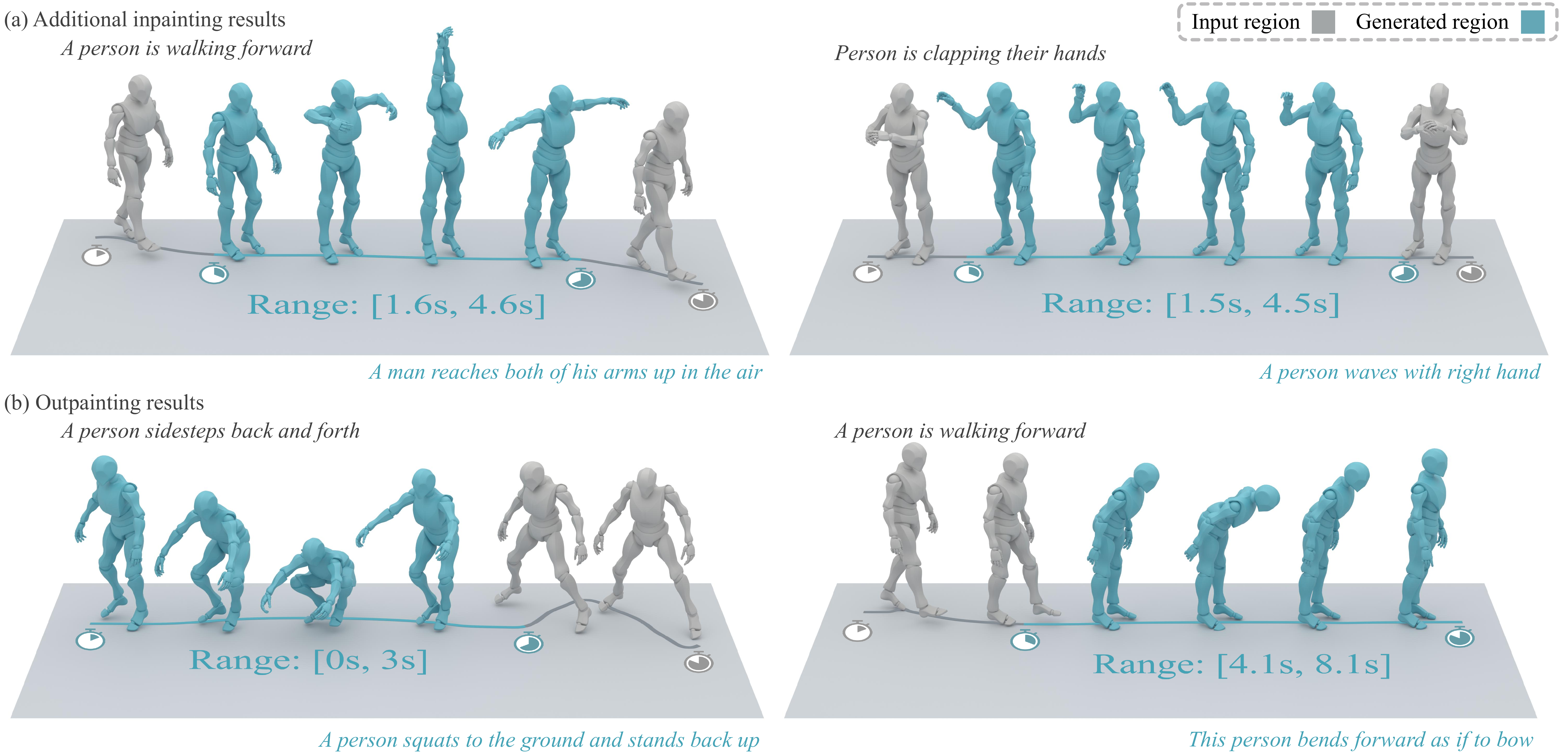}
    \caption{Qualitative results of motion editing. (a) Inpainting generates text-conditioned motions within the selected interval.
(b) Outpainting extends the motion beyond the observed region based on the text prompt. Gray and blue indicate the input and generated regions, respectively. }
    \label{fig:suppl_qual_edit}
\end{figure*}

\section{Additional Experiments}
\label{sec:supp_additional}
\subsection{Results on KIT-ML}
\label{sec:supp_kitml}
We additionally evaluate KATok on KIT-ML~\cite{kitml}, reporting text-to-motion generation and motion reconstruction results.

\noindent \textbf{KIT-ML Dataset.}
KIT-ML contains 3{,}911 motion sequences and 6{,}278 text descriptions, recorded at 12.5 fps with a 21-joint skeleton.
We follow the standard data split and adopt the 64-dimensional motion representation, with sequence lengths ranging from 24 to 196 frames.
We use the same architecture as for HumanML3D and Motion-X, with a shorter training schedule to accommodate the smaller dataset size.
The joint reconstruction loss is scaled by $10^{-3}$ to account for joint coordinates expressed in millimeters.

\noindent\textbf{Comparison with State-of-the-Art Methods.}
As shown in Table~\ref{tab:kitml-katok-generation}, KATok achieves the best R-Precision, gFID, and MM-Dist, while matching the highest CLIP-Score.
It reduces gFID by 20.5\% compared to LG-Tok, which indicates that decoupling content and pacing remains effective on a smaller dataset with a different skeleton and frame rate.

\noindent \textbf{Qualitative Results.}
For qualitative evaluation on KIT-ML, we adjust the neck orientation and correct the left-right inversion between text descriptions and motion representations for visualization.
As shown in Figure~\ref{fig:suppl_qual_kitml}, KATok generates diverse and coherent motions that closely follow the text descriptions, including stair climbing, jumping, dancing, and turning.


\subsection{Additional Ablation Studies}
\label{sec:supp_ablation}
\noindent \textbf{Guidance and Noise Ablations.}
We investigate the effects of two inference-time hyperparameters: the classifier-free guidance scale $\lambda_g$ and the initial Gumbel noise scale $g_0$.
As shown in Figure~\ref{fig:guidance_ablation}(a), we first vary $\lambda_g$ to examine its impact on generation quality, text-motion alignment, and diversity.
Based on FID, we select $\lambda_g=7$, $3.5$, and $3$ for HumanML3D, KIT-ML, and Motion-X, respectively.
With the guidance scale fixed, we further examine the effect of $g_0$ in Figure~\ref{fig:guidance_ablation}(b).
Increasing the noise scale generally improves Multimodality, while excessive noise provides diminishing diversity gains and may affect text-motion alignment.
We therefore select $g_0$ by balancing Multimodality and Top-1 R-Precision, favoring settings that improve diversity without substantially degrading alignment.
This yields $g_0=2$, $5$, and $5$ for HumanML3D, KIT-ML, and Motion-X, respectively.


\noindent \textbf{Effect of OOD Training Data.}
We further investigate the impact of including out-of-distribution (OOD) clips in generator training on Motion-X.
Following LG-Tok~\cite{lgtok}, we extend the generator's training data to match that of the tokenizer while retaining the original in-distribution test set.
As shown in Table~\ref{tab:motionx-katok-ood-generation}, incorporating OOD clips improves gFID and Multimodality, with slight decreases in Top-1 R-Precision and CLIP-Score.
These results suggest that additional OOD data can enhance motion fidelity and diversity, albeit with a modest trade-off in text-motion alignment.

\subsection{Failure Cases}
\label{sec:supp_failurecases}
In this subsection, we present three representative failure cases.
First, root yaw can be under-represented (Figure~\ref{fig:suppl_failure_cases}(a)). When the body turns as a near-rigid whole, as in
a pirouette, the pose changes little while the heading sweeps a full circle,
so the turn occupies a short arc-length interval. More dynamic turns such as jump turns
reconstruct well, but generation remains unstable when a standing rotation is specified, often resulting in unstable spins and undershooting the desired turn angle.
Second, fine-grained or domain-specific terms can be read
literally (Figure~\ref{fig:suppl_failure_cases}(b)). Our model succeeds in rendering a ``Gangnam Style" dance (Figure~\ref{fig:suppl_qual_motionx}), but a krump ``Kick Back Dance" (Figure~\ref{fig:suppl_failure_cases}) caption yields literal kicking back while performing a generic dance.
Third, speed cues attached to different body parts are not followed
independently. As shown in Figure~\ref{fig:suppl_failure_cases}(c), the walking
speed is reversed while the wave does not follow a clear trend. As KATok uses a single pacing function for the whole body, per-part tempo can only be expressed through the content tokens.

\subsection{Motion Editing}
\label{sec:supp_editing}
We explore two training-free applications of KATok for motion editing: inpainting and outpainting.

\noindent \textbf{Motion Inpainting.}
Following the procedure described in Sec.~\ref{sec:supp_inpainting}, KATok generates text-conditioned motions within selected temporal intervals while preserving the surrounding context.
As shown in Figure~\ref{fig:suppl_qual_edit}(a), the model replaces portions of walking and clapping motions with new actions, such as raising both arms and waving the right hand, according to the target descriptions.
These results demonstrate that KATok can generate distinct motion content within specified intervals while maintaining the observed frames.

\noindent \textbf{Motion Outpainting.}
We extend the same procedure to motion outpainting, generating new motion segments before or after the observed sequence.
As illustrated in Figure~\ref{fig:suppl_qual_edit}(b), KATok generates a squatting motion preceding a sidestepping sequence and a bowing motion following a walking sequence.
The generated segments follow the target text descriptions while preserving the original motion context.


\subsection{Execution Speed Comparisons}
\label{sec:supp_execspeed_comparisons}
\begin{figure*}[t]
    \centering
    \includegraphics[width=\linewidth]{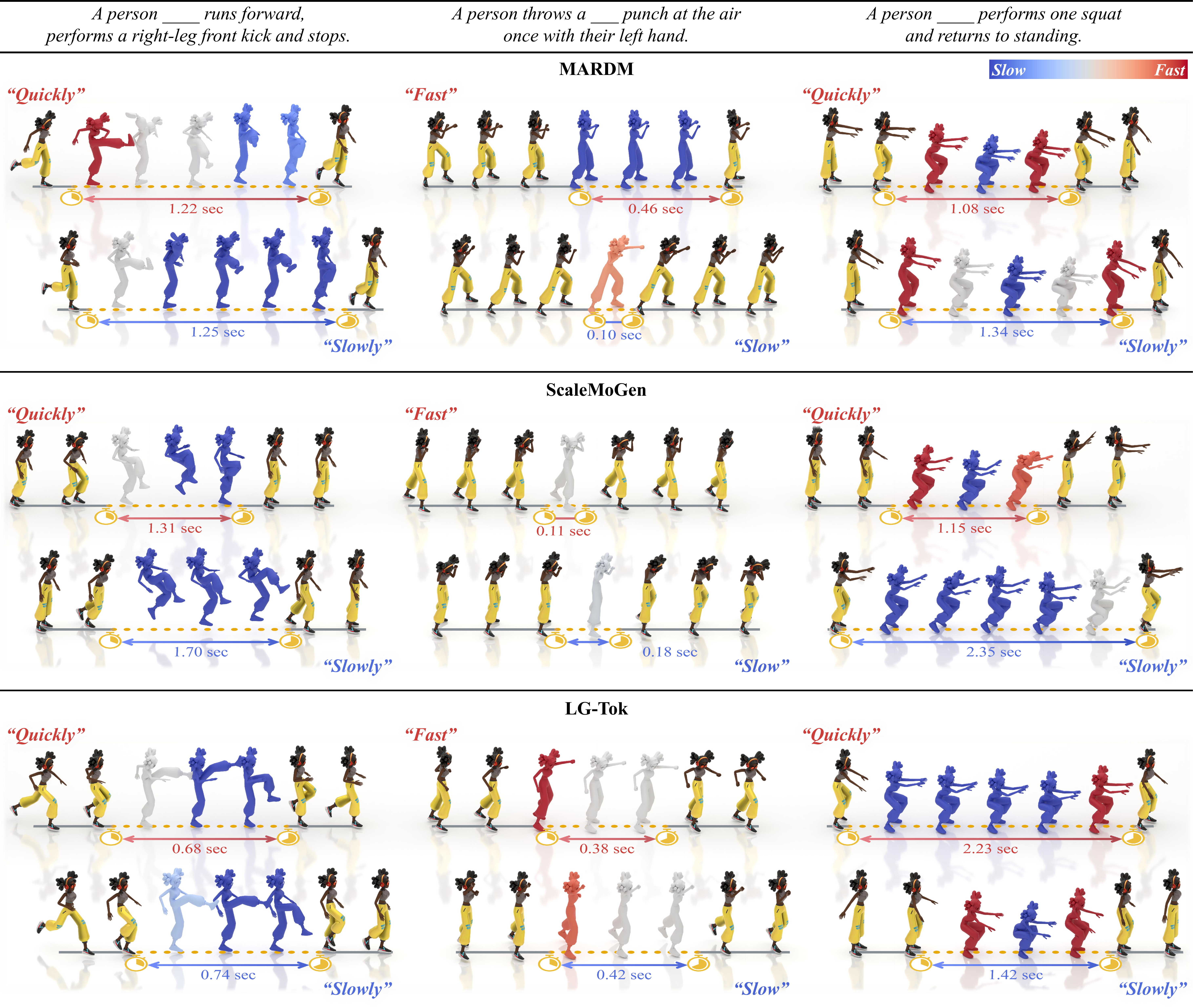}
    \caption{Speed control comparison results for MARDM~\cite{mardm}, ScaleMoGen~\cite{scalemogen} and LG-Tok~\cite{lgtok}. No baseline responds to the speed prompt consistently across the provided actions. Results for KATok are shown in Figure~1 of the main paper.}
    \label{fig:suppl_teaser_comparisons}
\end{figure*}

To assess how existing text-to-motion models respond to execution speed cues, we compare MARDM~\cite{mardm}, ScaleMoGen~\cite{scalemogen}, and LG-Tok~\cite{lgtok} under fast and slow text conditions while keeping the target sequence length fixed.
As shown in the Figure~\ref{fig:suppl_teaser_comparisons}, these methods exhibit inconsistent responses to speed cues, with some producing similar or even reversed action durations.
In contrast, KATok adjusts the execution speed according to the text instructions while preserving the underlying motion content.

\subsection{Additional Qualitative Results}
\label{sec:supp_qual}
\begin{figure*}[t]
    \centering
    \includegraphics[width=\linewidth]{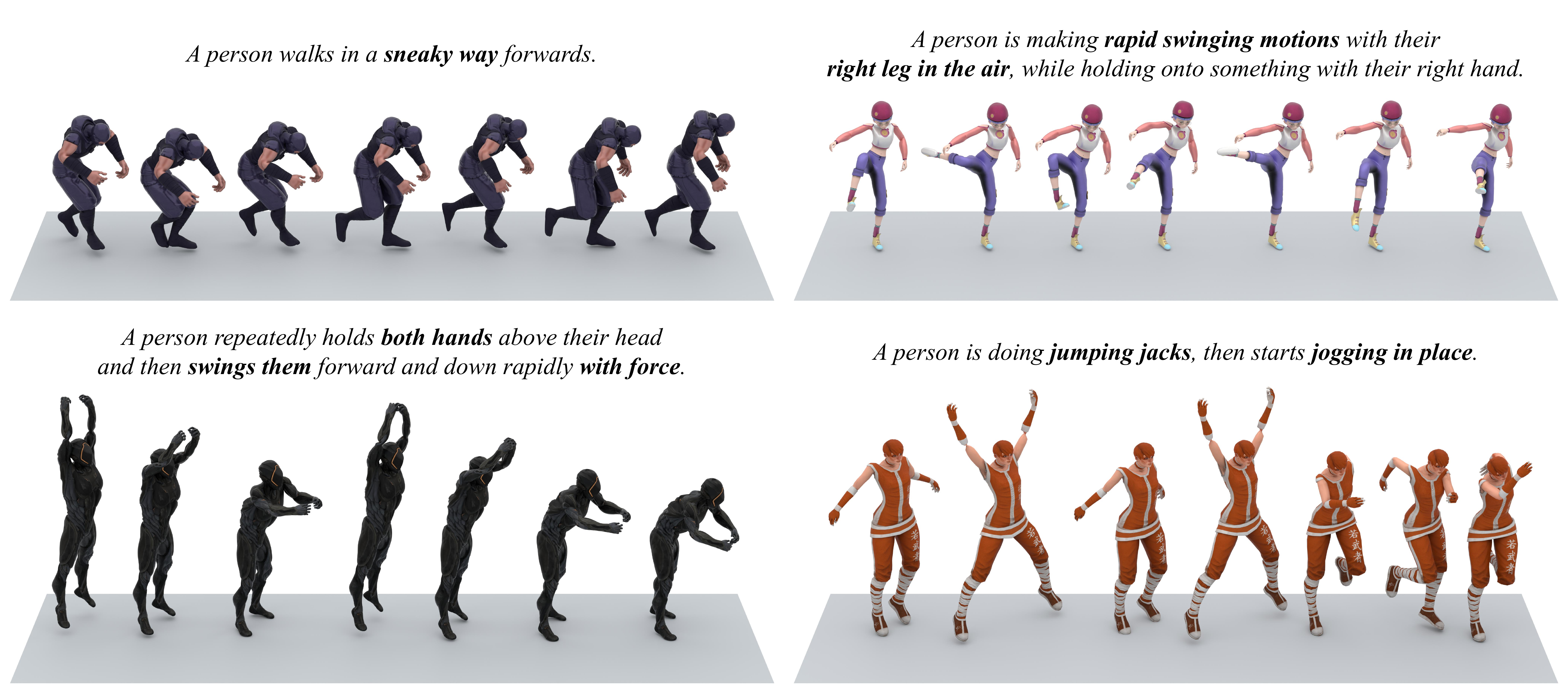}
    \caption{Additional qualitative results on HumanML3D.}
    \label{fig:suppl_qual_humanml}
\end{figure*}

\begin{figure*}[t]
    \centering
    \includegraphics[width=\linewidth]{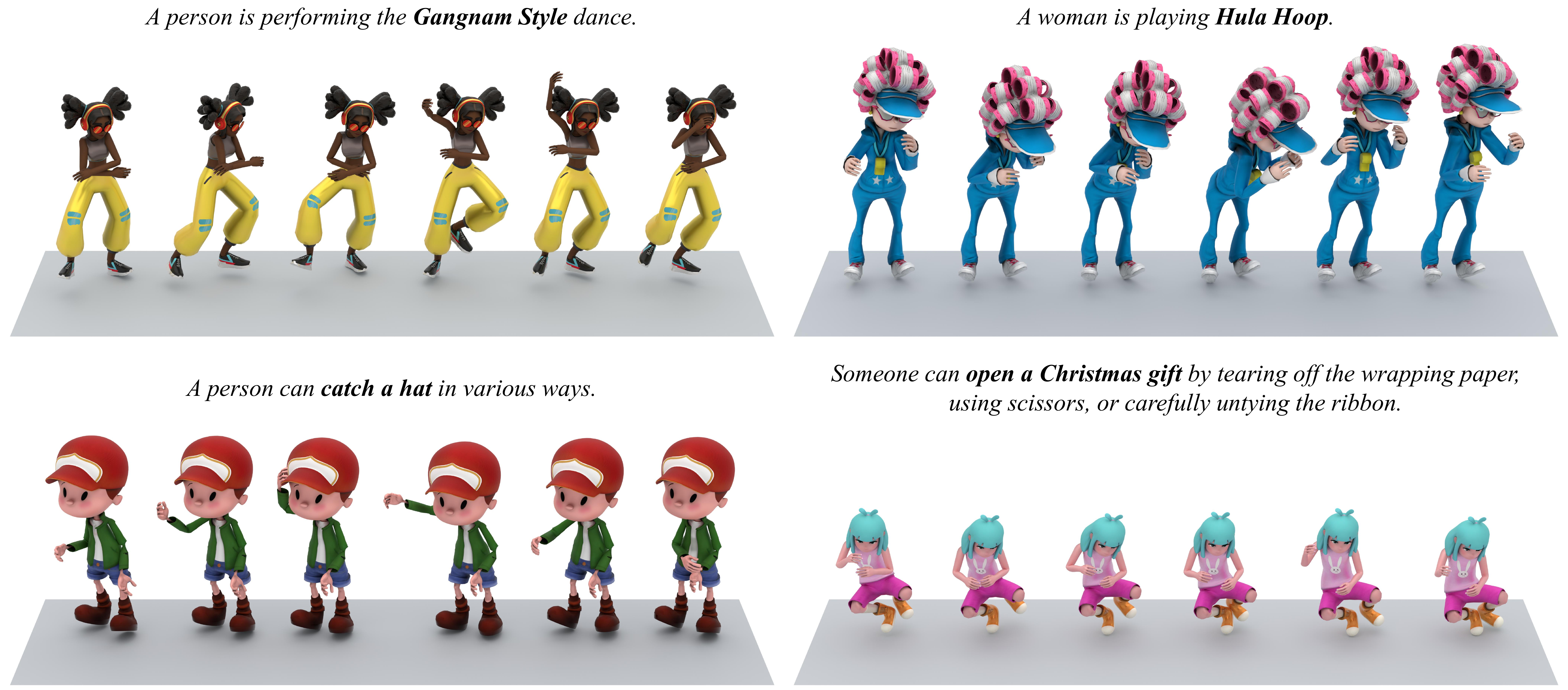}
    \caption{Qualitative results on Motion-X.}
    \label{fig:suppl_qual_motionx}
\end{figure*}

We provide additional qualitative results on HumanML3D and Motion-X.
As shown in \Cref{fig:suppl_qual_humanml,fig:suppl_qual_motionx},
KATok generates diverse and coherent motions that align well with a wide range of text descriptions.

\end{document}